\pdfoutput=1
\documentclass[11pt]{article}
\usepackage[final]{acl}   
\usepackage{times}
\usepackage{latexsym}
\usepackage[T1]{fontenc}
\usepackage[utf8]{inputenc}
\usepackage{microtype}
\usepackage{graphicx}
\usepackage{booktabs}
\usepackage{multirow}
\usepackage{amsmath}
\usepackage{xcolor}
\usepackage[table]{xcolor}
\usepackage{multirow, graphicx, booktabs}
\definecolor{babyblue}{HTML}{89CFF0}
\usepackage{pifont}      
\usepackage{graphicx}    
\usepackage{makecell}

\newcommand{\cmk}{\textcolor{babyblue!60!black}{\ding{51}}}
\newcommand{\xmk}{\textcolor{gray!40}{\ding{55}}}

\newcommand{\benchname}{Rosheta}

\usepackage[most]{tcolorbox}
\usepackage{capt-of}

\definecolor{roshetadark}{RGB}{70, 130, 180}   
\definecolor{roshetalight}{RGB}{240, 247, 252} 
\definecolor{roshetaframe}{RGB}{70, 130, 180}

\newtcolorbox{promptbox}[2][]{%
  enhanced, breakable,
  colback=roshetalight, colframe=roshetaframe,
  colbacktitle=roshetadark, coltitle=white,
  fonttitle=\bfseries\small, fontupper=\small,
  title={#2},
  boxrule=0.6pt, arc=1pt,
  left=4pt, right=4pt, top=3pt, bottom=3pt,
  toptitle=2pt, bottomtitle=2pt,
  #1}

\title{\benchname{}: Can Vision–Language Models Read What Pharmacists Read? A Benchmark for Handwritten, Code-Switched Prescriptions}

\author{
 \textbf{Youssef Mohamed}\textsuperscript{1}, \textbf{Imran Razzak}\textsuperscript{1,2}, \textbf{Xiuying Chen}\textsuperscript{1,\dag}\\
  \textsuperscript{1}Mohamed bin Zayed University of Artificial Intelligence, Abu Dhabi, UAE\\
  \textsuperscript{2}University of New South Wales, Sydney, Australia\\
 \texttt{\{youssef.mohamed,imran.razzak,xiuying.chen\}@mbzuai.ac.ae}
}

\begin{document}
\maketitle
\begingroup
\renewcommand{\thefootnote}{\textsuperscript{\dag}}%
\footnotetext{Corresponding author.}%
\endgroup

\begin{abstract}
Misread handwritten prescriptions harm patients, yet no one has
measured against an expert standard whether vision--language models
(VLMs) can read them, meaning recover a complete, structured
medication order rather than a transcript of the ink. We present
\textbf{Rosheta}: 2,000 real handwritten Egyptian prescriptions
(6,651 medication items, 89\% Arabic--English code-switched) with
pharmacist-verified gold annotations and validated field-specific
scoring. We evaluate 20 open and closed VLMs against three
independent pharmacists, all scored by the identical pipeline on a
shared 500-prescription subset. Pharmacists reach 94.3\%
identification F1 and 87.4\% complete-order accuracy; the best model
on each criterion reaches 35.3\% F1 and 1.6\% complete orders, a
roughly fifty-fold gap. The failure is upstream: given the gold
content as clean text, even 2B--8B open models score 96--98\% under
the identical prompt and scoring. On images, models degrade most,
and fail silently, on the least legible prescriptions, and their
wrong-name errors resolve to real drugs from different therapeutic
classes: plausible, clinically hazardous misreads confirmed by
blinded pharmacist audit. Current VLMs cannot be trusted to read
prescriptions unaided; Rosheta provides the expert-anchored measure
of when they can. Our code and data are available at
\url{https://github.com/youssefkhalil320/Rosheta_benchmarking}.
\end{abstract}

\section{Introduction}
\label{sec:intro}
\begin{figure*}[t]
\centering
\includegraphics[width=0.92\textwidth]{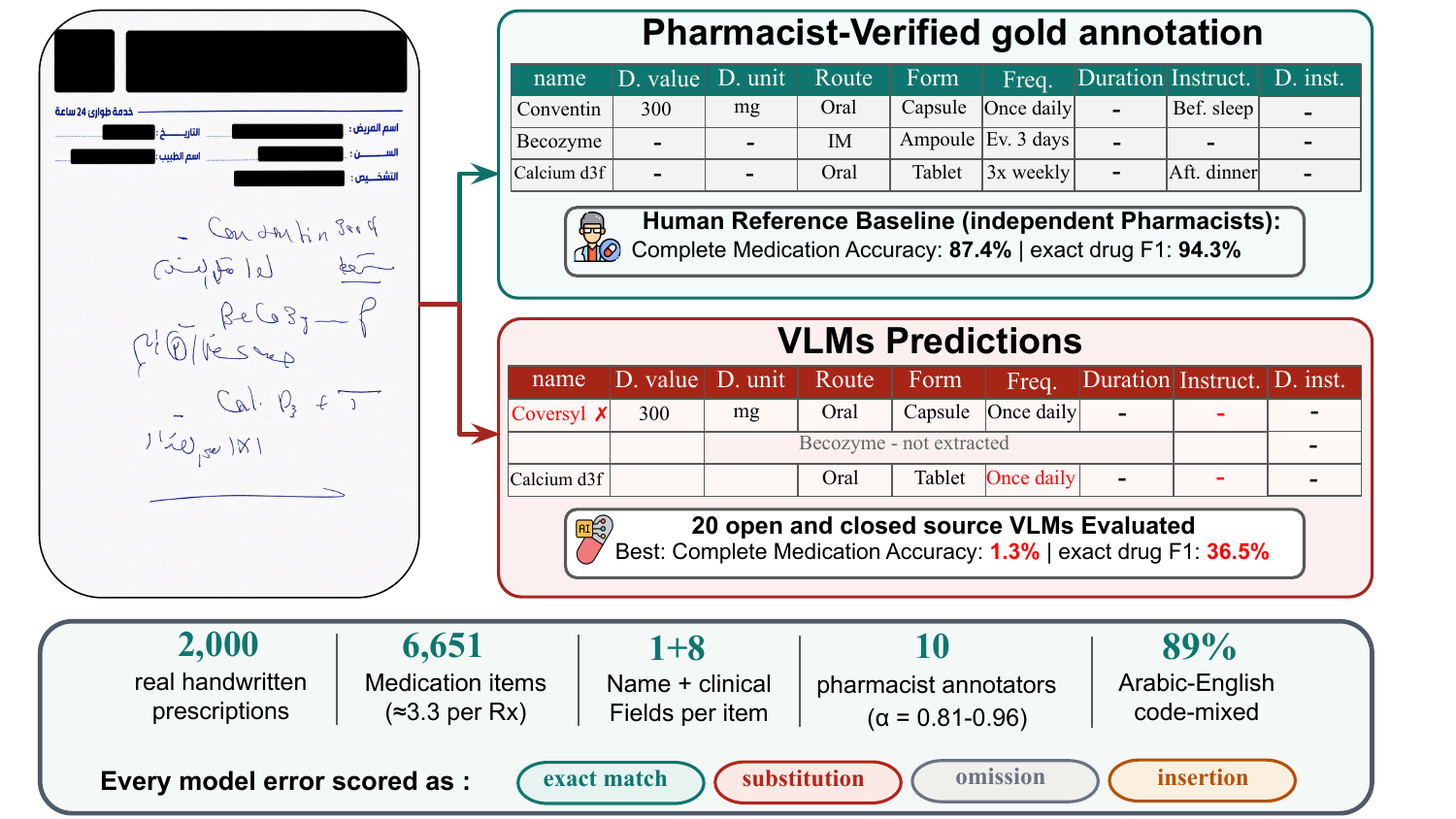}
\caption{The \benchname{} task: a real handwritten Egyptian
prescription (personal information masked), its pharmacist-verified
gold annotation, and the best VLM's prediction, which substitutes a
different-class drug (\textit{Coversyl} for \textit{Conventin}),
omits one medication, and loses the fields of a drug it finds. On a
shared 500-prescription subset scored by the identical pipeline,
pharmacists reach 87.4\% complete-medication accuracy against the
best VLM's 1.6\% (Table~\ref{tab:human}).}
\label{fig:teaser}
\end{figure*}

Handwritten prescriptions remain the default way medications are
ordered across much of the world, and reading them wrong hurts
patients. Hospital studies on three continents identify illegible
handwriting as a persistent cause of medication error
\cite{calligaris2009errors,brits2017,sendlhofer2019}, and
look-alike/sound-alike (LASA) name confusion alone underlies an
estimated 6.2--14.7\% of medication error events
\cite{bryan2021,bryan2015}. Nor is the problem receding: WHO reports national electronic
health record systems in under half of countries and only 15\% of
low-income ones \cite{who2016ehealth}, computerized-prescribing
adoption remains low across the developing world
\cite{mogharbel2021cpoe}, and Egyptian outpatient prescribing has
only begun to digitize \cite{kenawy2019egypt}, so handwritten
prescriptions will keep reaching pharmacists for years. What makes their misreads dangerous is that they are not
noise: the misread name is a real drug, plausible enough to
survive a sanity check \cite{heck2020}. Our study setting, Egypt,
is a maximally hard instance of this global problem: drug names
appear in Latin script as abbreviated brand names, instructions in
colloquial Egyptian Arabic, and every line switches language,
script, and writing direction, on cursive, degraded input.

Can vision--language models (VLMs) do this reading? Their strength on
document-understanding benchmarks \cite{mathew2021,kitab2025} makes
prescription reading a natural and safety-critical target, but no
resource can currently test it. Existing prescription datasets are
transcription tasks over isolated word crops, monolingual, without
structure or clinician-verified labels
\cite{mia2024,rxhandbd2026,ali2024}; generic document benchmarks
reward string similarity rather than clinical correctness; and Arabic
document AI covers printed text and manuscripts, not clinical
handwriting \cite{kitab2025,muharaf2024}. No existing resource
measures what a pharmacist actually produces: a complete, structured,
correct medication order.

\benchname{} makes it measurable: 2{,}000 real handwritten Egyptian
prescriptions (6{,}651 medication items, 89\% Arabic--English
code-mixed), each independently double-annotated with the medication
name, eight clinical fields, and a diagnosis by ten licensed
pharmacists under a calibrated, agreement-controlled protocol with
senior adjudication, plus per-prescription readability and
image-quality ratings. On it we evaluate 20 open and closed VLMs,
and, as a true human reference, three independent pharmacists who
completed the identical task on a 500-prescription subset and were
scored by the identical pipeline.

We ask: (\textbf{RQ1}) Can current VLMs recover complete,
structured medication orders from real handwritten prescriptions?
(\textbf{RQ2}) Where does failure occur: finding the medication,
naming it, or recovering its fields? (\textbf{RQ3}) How does
performance degrade with legibility? (\textbf{RQ4}) Are wrong-name
errors clinically hazardous?

On the shared subset, the best model's exact
medication-identification F1 is 35.3\% against the pharmacists'
94.3\%, and the complete-order gap (name plus all eight fields) is
roughly fifty-fold: 87.4\% versus 1.6\%; over the full corpus no
model gets more than 3 of 2{,}000 prescriptions fully right
(\S\ref{sec:results}). The bottleneck is upstream content recovery,
not structuring: given clean text, even 2B--8B open models reach
96--98\% under the identical prompt and scoring
(\S\ref{sec:oracle}). Errors follow a capability ordering: strong
models find drugs and misname them, weak models never find them
(\S\ref{sec:results}). All 20 models degrade monotonically as
legibility drops, failing hardest exactly where help is needed most
(\S\ref{sec:analysis}), and every model commits the LASA error the
safety literature warns about: wrong names that resolve to real
drugs of a different therapeutic class, confirmed by blinded
pharmacist audit (\S\ref{sec:results}).

Our contributions: (1) \textbf{\benchname{}}, the first
pharmacist-verified benchmark for full structured prescription
understanding on real handwritten, code-switched prescriptions
(\S\ref{sec:dataset}); (2) a \textbf{validated evaluation
methodology}: strict assignment-based matching, a
substitution/omission taxonomy, and field scoring validated against
pharmacist equivalence judgments ($\kappa$=0.850; held-out 0.83;
inter-pharmacist 0.882; \S\ref{sec:method}); (3) an
\textbf{independent human reference} scored by the unchanged
pipeline, quantifying a $\sim$50$\times$ complete-order gap
(\S\ref{sec:results}); and (4) a \textbf{diagnostic analysis} of
why models fail: a transcription-oracle experiment isolating
perception and a blinded pharmacist audit of wrong-drug errors
(\S\ref{sec:results}--\S\ref{sec:analysis}).

\section{Related Work}
\label{sec:related}

\paragraph{Medication extraction reads typed text.}
Structured medication-order extraction is a canonical clinical NLP
task with a benchmark lineage from i2b2 2009 \cite{uzuner2010i2b2}
through MADE and n2c2 \cite{jagannatha2019overview,henry2020} to
LLM-based extraction and review, where LLMs rival pharmacists on
clean text \cite{richterpechanski2025medication,yang2025human}. All
of it presupposes the order has been read. \benchname{} moves the
same schema to the handwritten page, and shows perception, not
reasoning, is the unsolved step.

\paragraph{Prescription recognition transcribes, not understands.}
Handwritten-prescription resources reduce the task to name
transcription (word crops, name-only page labels, name-only systems
\cite{mia2024,rxhandbd2026,ali2024,pavithiran2022doctors}), with no
clinical fields, no annotator qualifications, and no agreement
reporting, despite the large expert--lay gap in legibility judgment
\cite{brits2017}. A recent forms benchmark \cite{han2026forms} is
structured but covers neither prescriptions nor Arabic.

\paragraph{Document and medical VLM evaluation.}
This line supplies our methodology, not our task: KIEval's record-level
grouping \cite{kieval2025} motivates our assignment-based matching,
PET2Rep's output collapse \cite{zhang2025pet2rep} our parse-validity
reporting, and DocVQA our measured human ceiling \cite{mathew2021}.
MedRepBench, the closest analogue, reads printed Chinese
reports \cite{shang2025medrepbench}; hallucination benchmarks show
model errors are dangerous because plausible \cite{nguyen2026med},
mirroring the clinical LASA literature behind RQ4. Our LLM judge is
validated against expert labels and audited for
known judge biases \cite{zheng2023judging,wang2024large}.

\paragraph{Arabic document AI stops before clinical handwriting.}
Rapid recent progress targets printed text
\cite{kitab2025,camel2024,ain2025,qalam2024,qari2025,hennara2025baseer};
handwriting corpora are non-clinical \cite{khatt2012,muharaf2024},
medical benchmarks text-only \cite{medarabiq2025}, and
Arabic--English code-switching studied in speech and social media
\cite{arzen2020,sabty2024} but never in handwritten images, where one
line switches language, script, and direction at once.

Table~\ref{tab:related} summarizes: \benchname{} is alone at the
intersection of handwritten, clinical, structured, code-switched, and
expert-verified.

\begin{table}[t]
\centering
\small
\setlength{\tabcolsep}{3.5pt}
\renewcommand{\cellalign}{lc}
\begin{tabular}{@{}l@{\hskip 5pt}cccccc@{}}
\toprule
Resource & HW & Ord & Exp & Agr & CS & HR \\
\midrule
\makecell[l]{i2b2 2009\\{\scriptsize\citep{uzuner2010i2b2}}}          & \xmk & \cmk & \cmk & \cmk & \xmk & \xmk \\
\makecell[l]{Rx word data\\{\scriptsize\citep{mia2024,rxhandbd2026}}} & \cmk & \xmk & \xmk & \xmk & \xmk & \xmk \\
\makecell[l]{Page-level Rx\\{\scriptsize\citep{ali2024}}}             & \cmk & \xmk & \xmk & \xmk & \xmk & \xmk \\
\makecell[l]{MedRepBench\\{\scriptsize\citep{shang2025medrepbench}}}  & \xmk & \cmk & \cmk & \xmk & \xmk & \xmk \\
\makecell[l]{Forms bench.\\{\scriptsize\citep{han2026forms}}}         & \cmk & \xmk & \xmk & \xmk & \xmk & \xmk \\
\midrule
\rowcolor{babyblue!20}
\textbf{\benchname{} (ours)} & \cmk & \cmk & \cmk & \cmk & \cmk & \cmk \\
\bottomrule
\end{tabular}
\caption{\benchname{} vs.\ prior resources. HW: handwritten images;
Ord: full structured medication order (name bound to all clinical
fields); Exp: expert-verified labels; Agr: annotator agreement
reported; CS: code-switched; HR: independent human reference scored
by the identical pipeline.}
\label{tab:related}
\end{table}

\section{The \benchname{} Benchmark}
\label{sec:dataset}

\subsection{Source and De-identification}
\label{sec:source}
\benchname{} contains 2{,}000 photographs of real handwritten
prescriptions by Egyptian physicians, collected between November
2025 and April 2026 from publicly accessible online sources, each openly posted and
retrieved without login or authentication; we gathered no account
data (Ethical Considerations).

We manually reviewed every image before annotation and irreversibly
redacted all personal information (patient, prescriber, and clinic
identifiers; full list in Ethical Considerations) by opaque masking
directly on the image, flattened into pixels, and checked a second
time. Manual redaction means
coverage does not depend on a detector's recall: the documented
failure mode of automated de-identification for scanned clinical
documents \cite{rempe2025identification,rutherford2021dicom}. Only
redacted images entered the annotation pipeline and the released
corpus, which therefore contains no directly identifying information
about any patient or prescriber. As a linkage audit, we queried all
2{,}000 redacted images against Google Lens, Bing Visual Search, and
TinEye in September 2026; none returned an original post or source
page. Release requires a research-only agreement (Ethical
Considerations). What remains is what makes the task hard: cursive,
often abbreviated Latin-script brand names, colloquial Egyptian
Arabic instructions, irregular layout, and variable capture quality
(Figure~\ref{fig:teaser}).

\subsection{Annotation Schema}
Each prescription is annotated with a prescription-level diagnosis
and a list of medication items, each carrying the medication name and
eight clinical fields: dose value, dose unit, route, dosage form,
frequency, duration, dosage instructions, and special instructions
(Appendix~\ref{app:schema}). Route, form, and dose unit use
controlled vocabularies; frequency and duration are canonicalized;
the two instruction fields are free text. Annotators transcribe what is
visibly written: the brand name as written, one fact per field,
\texttt{null} for absent or unreadable values, and no inference from
medical knowledge, so the gold standard reflects the document, not
the annotator's pharmacology. The corpus totals 6{,}651 gold
medication items ($\approx$3.3 per prescription; per-field density in
Appendix~\ref{app:density}).

\subsection{Annotation Protocol and Reliability}
\label{sec:annotation}
Ten licensed pharmacists produced these annotations, recruited
through a professional network independent of the authors, each with
verified Egyptian Syndicate of Pharmacists membership and at least
three years of practice experience; a senior pharmacist (five years)
adjudicated disagreements, and all completed a training session on the written guidelines (Appendix~\ref{app:guidelines}). All ten
independently annotated a shared calibration sample of 50
prescriptions; two independently annotated each of the remaining
1{,}950, and the senior adjudicator resolved all disagreements. No
prescription in the released corpus carries a single-annotator
label. We paid annotators per prescription at professional Egyptian
pharmacist rates and divided the workload equally, 440 prescriptions
each (Appendix~\ref{app:guidelines}).

We measured reliability at two points. On the calibration sample
($\approx$250 medication lines), agreement is high on every field:
Krippendorff's $\alpha$ spans 0.81 (diagnosis) to 0.96 (dose unit),
with mean pairwise agreement of 84.0--97.4\%
(Appendix~\ref{app:agreement}). Across the full corpus, the two
production annotations agree (before adjudication, under the
field-specific rules below) on 92.0\% of field decisions
(Appendix~\ref{app:agreement}).

Free text needs special handling, since harmless surface variation
should not count as disagreement: for the two instruction fields,
annotators agree on exact match \emph{or} chrF above a threshold, and
everything else is adjudicated. We set the threshold on $\approx$13{,}500 pharmacist-labeled pairs
from the pilot: chrF $\geq 0.80$ yields 1.0\% false agreements while
routing 32.5\% of pairs to adjudication
(Appendix~\ref{app:agreement}); non-exact diagnosis disagreements are
always adjudicated. The adjudicated label is the operational gold
standard. Agreement bounds reproducibility, not correctness: where
handwriting is genuinely ambiguous, even concordant experts may not
recover the prescriber's intent \cite{mathew2021}.

\subsection{Difficulty and Language Metadata}
\label{sec:metadata}
Annotators also rated each prescription's handwriting
readability (1--5) and image quality (1--5) and
recorded its language composition, enabling the difficulty-stratified
analyses of \S\ref{sec:analysis}. The metadata covers 76\% of the
corpus (1{,}527/2{,}000); the covered subset has slightly higher mean
model recall, so stratified analyses may modestly understate
full-corpus difficulty. Within it, 1{,}359 prescriptions (89.0\%) mix
Arabic and English, 168 are English-only, and none is Arabic-only:
the drug name, dose value, and unit are conventionally written in
English while instructions and frequency are written in Arabic, so a
single medication line routinely switches language, script, and
writing direction. This is a defining property of Egyptian
prescriptions, not a sampling artifact.

\section{Evaluation Methodology}
\label{sec:method}

\subsection{Task}
Given a single prescription image, a model must output the structured
record as JSON conforming to the schema of
Appendix~\ref{app:schema}: the diagnosis and the complete list of
medication items with all fields. We evaluate zero-shot with a fixed
extraction prompt (Appendix~\ref{app:prompt}) encoding the same rules
the annotators followed (preserve the visible brand name; one fact
per field; \texttt{null} for absent or unreadable values; no
inference from medical knowledge). Comparisons are robust to prompt
phrasing: four independently authored variants of this prompt yield
an identical model ordering (Kendall's $W$=1.0) that survives
adversarial pairing, with within-model variation 3--10$\times$
smaller than between-model gaps (Appendix~\ref{app:prompt-sens}).

\subsection{Matching and Identification Scoring}
\label{subsec:matching_ident}
We score identification in two stages: score strictly, then align
permissively to diagnose. First, predicted and gold names are
normalized (lowercasing, whitespace and hyphen/underscore
canonicalization) and paired one-to-one by exact normalized equality:
a \textbf{true positive} requires the exact name, because a
one-letter difference can denote a different, dangerous drug
\cite{bryan2015}. Precision, recall, and F1 come from this stage
alone, and exact matches are fixed before any residual alignment.
Second, residual errors are diagnosed in two further stages, each a
Hungarian one-to-one assignment: remaining predictions are aligned
to remaining gold medications by normalized Indel name similarity
($\geq$0.55); items still unmatched,
including unreadable-name cases, are aligned by weighted mean
agreement over dose, form, and frequency ($\geq$0.60, over at least
two comparable fields). Weights, comparable-field definitions, tie handling, and a worked
example are given in
Appendices~\ref{app:harness}--\ref{app:example}. An aligned pair is a
\textbf{substitution} (the model aimed at the drug and misnamed it),
an unaligned gold medication an \textbf{omission} (skipped), an
unaligned prediction an \textbf{insertion}. This permissive
alignment feeds only the error decomposition of \S\ref{sec:decomp},
never the leaderboard (no alignment choice can alter P/R/F1), and is
what lets us separate the two failure modes: an omission means the
model never registered the medication, a substitution that it found
the medication but misread the name, a distinction word-level
datasets cannot make. We validated the full pipeline against a
blinded manual classification of 50 readability-stratified
prescriptions (200 medication decisions): 95.5\% decision agreement, 96.9\% on substitution alignments (Appendix~\ref{app:harness}).

We report P/R/F1 over \emph{all} 2{,}000 prescriptions, scoring
invalid or empty output as failure (its gold medications become
omissions); this is the deployment-facing number. Because
structured-output collapse is itself a documented failure mode
\cite{zhang2025pet2rep}, validity is a first-class leaderboard
column, and we also report F1 over answered cases only: a gap
between the two exposes a score inflated by declining hard inputs.
Confidence intervals are prescription-level bootstrap 95\%
intervals.

\subsection{Validated Field Scoring}
\label{sec:fieldscoring}
Field scoring hinges on a silent decision: when is a predicted value
equivalent to gold? Rather than assume a metric, we validated
one per field against pharmacist judgment. Two pharmacists
independently labeled 1{,}440 prediction--gold pairs (180 per field,
stratified by model family and exact/non-exact status) as equivalent
or not, with senior adjudication (pooled $\kappa$=0.882; per-field
0.776--0.947). Four candidate metrics (exact match, normalized exact
match, thresholded chrF, and a frozen LLM judge) were each scored
against these labels, separately per field (Appendix~\ref{app:metric}).

The best scoring rule differs by field: \textbf{exact match} for the
closed-vocabulary fields (dose value, dose unit, route, form), where
it comes within 0.02--0.04 $\kappa$ of the inter-pharmacist
reference; \textbf{chrF} ($\tau$=0.70) for duration; and the
\textbf{LLM judge} for dosage instructions, special instructions,
and frequency (the last because the judge beat canonical-exact scoring) On free text, string metrics
collapse (exact-match $\kappa$=0.24 on special instructions vs.\
0.75 for the judge). Overall, field-specific scoring reaches
$\kappa$=0.850 against pharmacist labels, versus 0.643 exact-only
and 0.618 chrF-only, with a conditional false-correct rate of 2.9\%
(Table~\ref{tab:policy}, Appendix~\ref{app:metric}). Because these 1{,}440 pairs served both
selection and assessment, we additionally validated the frozen
policy on 240 new, disjoint pharmacist-labeled pairs (30 per field,
same stratification; no tuning): $\kappa$=0.83 (95\% CI 0.76--0.90),
accuracy 91.7\%, FP$_{\text{cond}}$=3.3\%, against an
inter-pharmacist $\kappa$ of 0.87 on the same pairs
(Appendix~\ref{app:metric}). The selection was not overfit.

\begin{table}[t]
\centering\small
\begin{tabular}{lccc}
\toprule
Scoring policy & $\kappa$ & Acc. & FP$_{\text{cond}}$ \\
\midrule
Inter-pharmacist ref. & 0.882 & 94.3\% & --- \\
All exact             & 0.643 & 81.5\% & 0.0\% \\
All chrF              & 0.618 & 81.2\% & 16.2\% \\
All LLM judge         & 0.821 & 91.3\% & 6.6\% \\
\rowcolor{babyblue!20}
\textbf{Field-specific (ours)} & \textbf{0.850} & \textbf{92.6\%} & \textbf{2.9\%} \\
\midrule
Field-specific, held-out & 0.83 & 91.7\% & 3.3\% \\
\bottomrule
\end{tabular}
\caption{Field-scoring policies vs.\ adjudicated pharmacist
equivalence labels (1{,}440 selection pairs).
FP$_{\text{cond}}$: share of human-non-equivalent pairs scored
correct (benchmark-inflating direction). Bottom row: the frozen policy on 240
disjoint held-out pairs. Per-field audit: Appendix~\ref{app:metric}.}
\label{tab:policy}
\end{table}

We selected the judge the same way: three candidates compared on 450
free-text pairs plus 50 embedded controls. The winner, a frozen
dated GPT-5 snapshot, reaches $\kappa$=0.799, within 0.023 of the
inter-pharmacist reference on the same pairs, passes 49/50 controls,
shows no family preference, and is position-insensitive
(Appendix~\ref{app:judge}). Its errors skew \emph{conservative},
falsely rejecting equivalent answers (14.2\%) more than accepting
wrong ones (6.3\%), so judge error deflates rather than inflates
model scores.

\begin{table*}[t]
\centering\small
\setlength{\tabcolsep}{4.5pt}
\renewcommand{\arraystretch}{0.92}
\begin{tabular}{llrrrrrr}
\toprule
& Model & Valid & P & R & F1 (all) & F1 (ans.) & Complete med. \\
\midrule
\multirow{6}{*}{\rotatebox[origin=c]{90}{Closed-source}}
& Gemini-3.1-Pro$^\dagger$~\citep{google2026gemini31} & \cellcolor{babyblue!22}73.7 & \cellcolor{babyblue!70}43.4 & \cellcolor{babyblue!70}31.5 & \cellcolor{babyblue!70}\textbf{36.5\,{\scriptsize$\pm$1.5}} & \cellcolor{babyblue!70}44.7 & \cellcolor{babyblue!43}0.84 \\
& Claude-Sonnet-5~\citep{anthropic2026sonnet5} & \cellcolor{babyblue!65}97.1 & \cellcolor{babyblue!42}29.7 & \cellcolor{babyblue!65}29.8 & \cellcolor{babyblue!53}29.8\,{\scriptsize$\pm$1.3} & \cellcolor{babyblue!41}30.0 & \cellcolor{babyblue!70}\textbf{1.34} \\
& Grok-4.5~\citep{xai2026grok45} & \cellcolor{babyblue!70}99.7 & \cellcolor{babyblue!40}28.4 & \cellcolor{babyblue!63}29.3 & \cellcolor{babyblue!51}28.8\,{\scriptsize$\pm$1.3} & \cellcolor{babyblue!39}28.8 & \cellcolor{babyblue!36}0.71 \\
& GPT-5.6-Luna~\citep{openai2026gpt56} & \cellcolor{babyblue!59}93.6 & \cellcolor{babyblue!32}24.5 & \cellcolor{babyblue!44}22.6 & \cellcolor{babyblue!38}23.5\,{\scriptsize$\pm$1.2} & \cellcolor{babyblue!30}24.2 & \cellcolor{babyblue!49}0.95 \\
& Gemini-2.5-Flash-Lite~\citep{comanici2025gemini25} & \cellcolor{babyblue!70}99.9 & \cellcolor{babyblue!26}21.7 & \cellcolor{babyblue!44}22.7 & \cellcolor{babyblue!34}22.2\,{\scriptsize$\pm$1.2} & \cellcolor{babyblue!26}22.2 & \cellcolor{babyblue!25}0.51 \\
& Claude-Haiku-4.5$^\dagger$~\citep{anthropic2025haiku45} & \cellcolor{babyblue!46}86.7 & \cellcolor{babyblue!8}12.8 & \cellcolor{babyblue!8}10.6 & \cellcolor{babyblue!8}11.6\,{\scriptsize$\pm$0.9} & \cellcolor{babyblue!6}12.1 & \cellcolor{babyblue!10}0.24 \\
\midrule
\multirow{14}{*}{\rotatebox[origin=c]{90}{Open-weight}}
& MiniMax-M3~\citep{minimax2026m3} & \cellcolor{babyblue!60}94.6 & \cellcolor{babyblue!23}20.2 & \cellcolor{babyblue!34}19.2 & \cellcolor{babyblue!28}19.7\,{\scriptsize$\pm$1.1} & \cellcolor{babyblue!22}20.1 & \cellcolor{babyblue!28}0.57 \\
& Qwen3-VL-235B-A22B$^\dagger$~\citep{bai2025qwen3vl} & \cellcolor{babyblue!36}81.0 & \cellcolor{babyblue!24}20.7 & \cellcolor{babyblue!28}17.4 & \cellcolor{babyblue!26}18.9\,{\scriptsize$\pm$1.2} & \cellcolor{babyblue!23}20.5 & \cellcolor{babyblue!17}0.36 \\
& Llama-4-Maverick~\citep{meta2025llama4} & \cellcolor{babyblue!69}99.6 & \cellcolor{babyblue!21}18.8 & \cellcolor{babyblue!32}18.8 & \cellcolor{babyblue!26}18.8\,{\scriptsize$\pm$1.1} & \cellcolor{babyblue!19}18.8 & \cellcolor{babyblue!18}0.39 \\
& Qwen2.5-VL-72B~\citep{bai2025qwen25vl} & \cellcolor{babyblue!70}99.9 & \cellcolor{babyblue!20}18.4 & \cellcolor{babyblue!31}18.4 & \cellcolor{babyblue!25}18.4\,{\scriptsize$\pm$1.1} & \cellcolor{babyblue!19}18.4 & \cellcolor{babyblue!9}0.21 \\
& Gemma-3-27B~\citep{gemmateam2025gemma3} & \cellcolor{babyblue!69}99.1 & \cellcolor{babyblue!14}15.8 & \cellcolor{babyblue!25}16.4 & \cellcolor{babyblue!19}16.1\,{\scriptsize$\pm$1.0} & \cellcolor{babyblue!14}16.1 & \cellcolor{babyblue!7}0.18 \\
& Qwen3-VL-32B$^\dagger$~\citep{bai2025qwen3vl} & \cellcolor{babyblue!29}77.6 & \cellcolor{babyblue!17}16.9 & \cellcolor{babyblue!17}13.5 & \cellcolor{babyblue!16}15.0\,{\scriptsize$\pm$1.1} & \cellcolor{babyblue!15}16.5 & \cellcolor{babyblue!4}0.12 \\
& Qwen2.5-VL-7B$^\dagger$~\citep{bai2025qwen25vl} & \cellcolor{babyblue!37}81.7 & \cellcolor{babyblue!13}15.2 & \cellcolor{babyblue!8}10.5 & \cellcolor{babyblue!10}12.4\,{\scriptsize$\pm$1.0} & \cellcolor{babyblue!10}13.8 & \cellcolor{babyblue!1}0.06 \\
& Gemma-3-12B~\citep{gemmateam2025gemma3} & \cellcolor{babyblue!70}99.9 & \cellcolor{babyblue!4}10.7 & \cellcolor{babyblue!11}11.6 & \cellcolor{babyblue!6}11.1\,{\scriptsize$\pm$0.8} & \cellcolor{babyblue!4}11.1 & \cellcolor{babyblue!10}0.23 \\
& Qwen3-VL-4B$^\dagger$~\citep{bai2025qwen3vl} & \cellcolor{babyblue!0}61.5 & \cellcolor{babyblue!9}13.3 & \cellcolor{babyblue!3}8.8 & \cellcolor{babyblue!5}10.6\,{\scriptsize$\pm$0.9} & \cellcolor{babyblue!8}13.2 & \cellcolor{babyblue!2}0.08 \\
& Mistral-Small~\citep{mistral2025small31} & \cellcolor{babyblue!70}99.8 & \cellcolor{babyblue!3}10.1 & \cellcolor{babyblue!5}9.5 & \cellcolor{babyblue!3}9.7\,{\scriptsize$\pm$0.8} & \cellcolor{babyblue!2}9.8 & \cellcolor{babyblue!0}0.05 \\
& Qwen3.5-2B~\citep{qwenteam2026qwen35} & \cellcolor{babyblue!67}98.5 & \cellcolor{babyblue!5}11.1 & \cellcolor{babyblue!2}8.7 & \cellcolor{babyblue!3}9.7\,{\scriptsize$\pm$0.8} & \cellcolor{babyblue!2}9.9 & \cellcolor{babyblue!1}0.06 \\
& Qwen2.5-VL-3B~\citep{bai2025qwen25vl} & \cellcolor{babyblue!69}99.1 & \cellcolor{babyblue!5}11.0 & \cellcolor{babyblue!2}8.6 & \cellcolor{babyblue!3}9.7\,{\scriptsize$\pm$0.8} & \cellcolor{babyblue!2}9.7 & \cellcolor{babyblue!1}0.06 \\
& Qwen3-VL-2B~\citep{bai2025qwen3vl} & \cellcolor{babyblue!61}94.7 & \cellcolor{babyblue!4}10.4 & \cellcolor{babyblue!0}7.9 & \cellcolor{babyblue!1}9.0\,{\scriptsize$\pm$0.9} & \cellcolor{babyblue!1}9.3 & \cellcolor{babyblue!1}0.06 \\
& Gemma-3-4B$^\dagger$~\citep{gemmateam2025gemma3} & \cellcolor{babyblue!52}89.8 & \cellcolor{babyblue!0}8.6 & \cellcolor{babyblue!2}8.5 & \cellcolor{babyblue!0}8.5\,{\scriptsize$\pm$0.9} & \cellcolor{babyblue!0}8.9 & \cellcolor{babyblue!9}0.21 \\
\bottomrule
\end{tabular}
\caption{Main results on \benchname{} (2{,}000 prescriptions; 6{,}651 gold medications). P/R/F1 use strict name match after canonicalization; \emph{F1 (all)} scores invalid output as failure ($\pm$: 95\% bootstrap CI half-widths), \emph{F1 (ans.)} conditions on valid output. \emph{Complete med.}: \% of gold medications with name and all eight fields correct. Shading: min--max per column (darker = higher). $^\dagger$: validity below 90\%. All values \%.}
\label{tab:main}
\end{table*}

\subsection{Human Reference}
\label{sec:human}
Finally, the same pipeline measures professional performance. Three
licensed pharmacists, independent of the ten gold annotators and
recruited and verified the same way, completed the identical task on
500 prescriptions (1{,}664 gold medications) drawn from the
metadata-covered corpus, stratified proportionally by readability
band; since models are scored on the same subset, the comparison is
internally exact. They worked independently, blind to gold and to
one another, from the same images, instructions, schema, and
interface as the original annotation, and were scored by the
unchanged production pipeline (\S\ref{sec:fieldscoring}). We report each pharmacist and a pooled reference (\S\ref{sec:overall}).

\section{Results}
\label{sec:results}

\subsection{The Task Is Effectively Unsolved}
\label{sec:overall}
Table~\ref{tab:main} gives the headline result. The best model,
Gemini-3.1-Pro, exactly identifies 36.5\% of prescribed medications
while failing to produce usable output on 26\% of prescriptions; its
answered-only F1 of 44.7\% shows how much of its lead over the
second-place model reflects non-response rather than reading. Among
models with essentially full coverage, the best is Claude-Sonnet-5
at 29.8\%; most models sit between 8\% and 30\%. The two F1 columns are nearly identical for 19 of 20 models, so the ranking is robust to how invalid output is handled. Rankings are also stable across
repeated runs: over three runs of 14 API-served models on a fixed
100-prescription subset, nine vary by at most 1.2 F1 points, the
band-spanning ordering holds in every run, and the widest range
(Gemini-3.1-Pro, 23.8--39.0) mirrors its validity instability;
near-tied adjacent positions are descriptive
(Appendix~\ref{app:repeat}).

\begin{table}[t]
\centering\small
\setlength{\tabcolsep}{4pt}
\begin{tabular}{lrrrr}
\toprule
Reader & Valid & F1 & F1 (ans.) & Compl. \\
\midrule
Pharmacist 1 & 100.0 & 94.6 & 94.6 & 87.5 \\
Pharmacist 2 & 100.0 & 92.7 & 92.7 & 85.0 \\
Pharmacist 3 & 100.0 & 95.5 & 95.5 & 89.7 \\
\rowcolor{babyblue!20}
\textbf{Pooled} & \textbf{100.0} & \textbf{94.3} & \textbf{94.3} & \textbf{87.4} \\
\midrule
Gemini-3.1-Pro$^\dagger$ & 74.2 & 35.3 & 41.8 & 0.96 \\
Claude-Sonnet-5 & 96.8 & 31.7 & 32.2 & 1.62 \\
Grok-4.5 & 99.4 & 28.2 & 28.2 & 0.84 \\
\bottomrule
\end{tabular}
\caption{Independent-pharmacist reference vs.\ the three strongest
models on the same 500-prescription readability-stratified subset
(1{,}664 gold medications), scored by the identical pipeline.
\emph{Compl.}: complete-medication accuracy (name and all eight
fields correct). $^\dagger$: output validity below 90\% on this
subset. All values \%.}
\label{tab:human}
\end{table}

Table~\ref{tab:human} quantifies the distance to professional
performance on a shared subset; because this subset comes from the
metadata-covered portion of the corpus, which is slightly easier
than the full benchmark (\S\ref{sec:metadata}), the human--model
comparison is scoped to it. Independent pharmacists reach
92.7--95.5 identification F1 with full coverage (no pharmacist
declined a single prescription), while the best model reaches
35.3 with a quarter of inputs unanswered: models exactly identify
roughly one third of the medications a pharmacist does. On the
clinically meaningful criterion, pharmacists produce a fully
correct medication order 87.4\% of the time; the best model on this
criterion (Claude-Sonnet-5, not the F1 leader, whose validity
failures cap it at 0.96\%) reaches 1.6\%, a gap of roughly
fifty-fold. The pharmacist ceiling of $\sim$94 (not 100) also
calibrates the task itself: a share of prescriptions is genuinely
ambiguous even to professionals.

Identification, however, is the easy part of the task. The final
column of Table~\ref{tab:main} applies the complete-order criterion, and the picture collapses: the best model on this criterion,
Claude-Sonnet-5, recovers 1.3\% of medications end to end (89 of
6{,}651), and no model extracts more than 3 of the 2{,}000
prescriptions fully correctly. Read as counts rather than
percentages, these numbers describe a task that is unsolved, not
merely imperfect.

Complete-medication accuracy credits correctly-null fields, common
in gold (Table~\ref{tab:app-density}), so it also reflects answer
propensity. On the 1{,}657 medications with all four
dispensing-critical fields populated, requiring the exact name plus
all four correct with no blank--blank credit, the best models reach
21.0\%, 16.8\%, and 15.9\% (Appendix~\ref{app:core}). The propensity confound is real in the
other direction too: conditional on an exact name match, the same
three models fill gold-null instruction slots on 23.2\%, 51.9\%,
and 68.8\% of medications, respectively. Reading the dispensing
core correctly, not declining to guess, is what separates models.
 
\subsection{Detection Precedes Transcription}
\label{sec:decomp}

\begin{figure}[t]
\centering
\includegraphics[width=0.90\columnwidth]{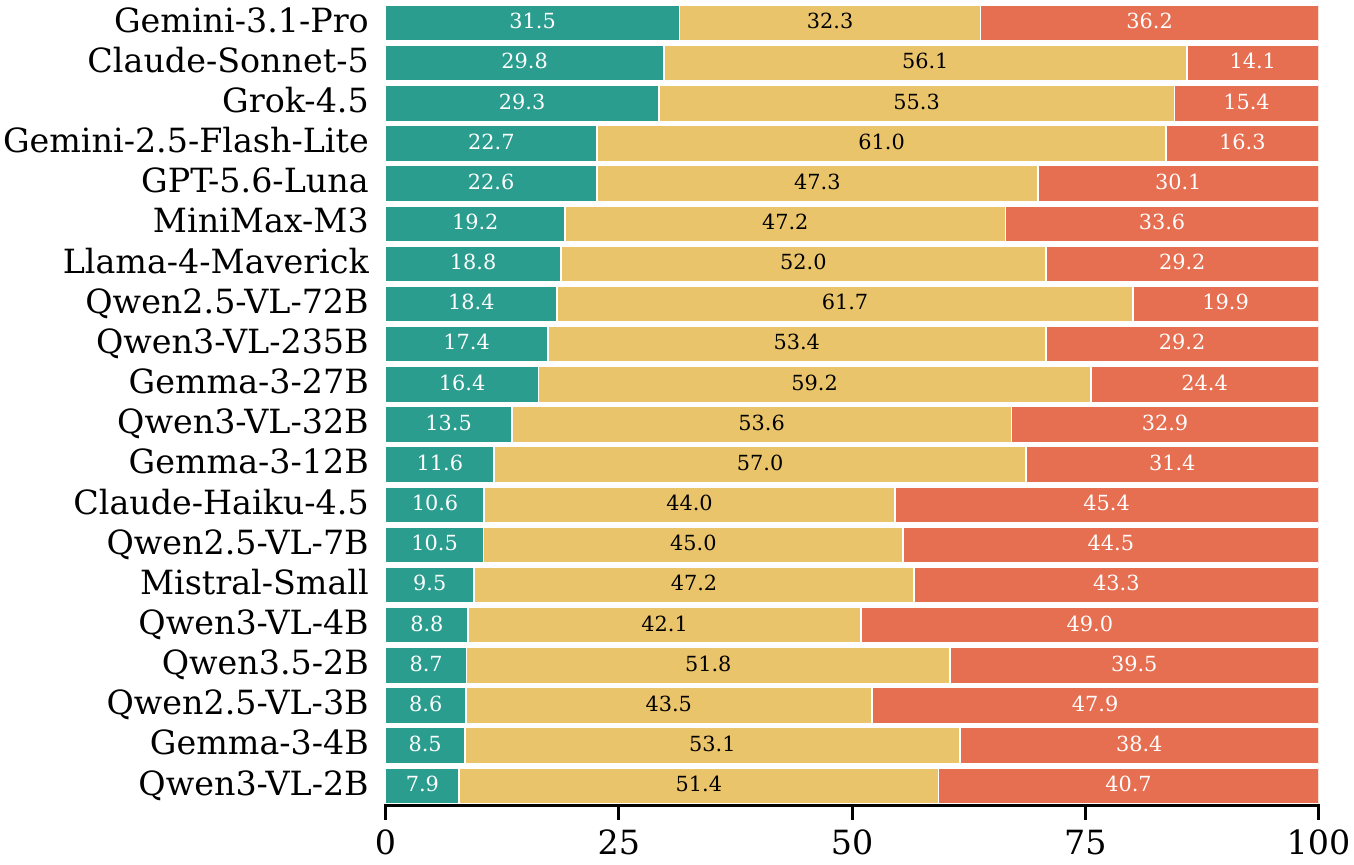}
\caption{Failure decomposition over the 6{,}651 gold medications. Stronger models convert omissions into substitutions: they find the medications and misname them. $^\dagger$Gemini-3.1-Pro's omission share is inflated by non-response (26\% invalid output), not genuine skipping.}
\label{fig:decomp}
\end{figure}

Where does the missing 63--92\% go? Figure~\ref{fig:decomp} decomposes every gold medication into exact identification, substitution (aligned but misnamed), and omission (never found), and a consistent ordering emerges. The strongest models are substitution-dominant (Sonnet-5 misnames four times as many medications as it fails to find), while the weakest are omission-dominant, never finding nearly half of them. Detecting that a medication is present emerges before transcribing its name correctly, and the same shift from omission toward substitution tracks model scale within every open-weight family (\S\ref{sec:scaling}). This axis is diagnostic in a way F1 is not: the two failure types call for different remedies, and as \S\ref{sec:danger} shows they carry different clinical risk.

The pharmacist reference sharpens this reading. On the shared 500-prescription subset, the three independent pharmacists show the same two error types at roughly a tenth of the strongest models' rates (Appendix~\ref{app:human-decomp}) but produced \emph{zero} insertions across 4{,}992 medication judgments, where the same three models added 148--261 medications with no gold counterpart. Professional reading errs by occasionally misnaming a drug it correctly located; model reading additionally invents medications, the error class a downstream reviewer is least prepared to anticipate.
 
\subsection{Fields: A Structural Gradient, and Free-Text Failure that Survives Finding the Drug}
\label{sec:fields}
\begin{table}[t]
\centering
\setlength{\tabcolsep}{2.5pt}
\resizebox{\columnwidth}{!}{%
\begin{tabular}{lrrrrrrrr}
\toprule
Model & DVal & DUnit & Rte & Frm & Frq & Dur & Ins & Spc \\
\midrule
Gemini-3.1-Pro
& \cellcolor{babyblue!40}57.5
& \cellcolor{babyblue!30}42.9
& \cellcolor{babyblue!57}81.0
& \cellcolor{babyblue!49}70.2
& \cellcolor{babyblue!38}55.0
& \cellcolor{babyblue!35}49.9
& \cellcolor{babyblue!2}3.3
& \cellcolor{babyblue!18}25.4 \\
Grok-4.5
& \cellcolor{babyblue!34}48.6
& \cellcolor{babyblue!25}35.9
& \cellcolor{babyblue!57}81.2
& \cellcolor{babyblue!40}57.5
& \cellcolor{babyblue!25}36.3
& \cellcolor{babyblue!17}24.5
& \cellcolor{babyblue!4}6.0
& \cellcolor{babyblue!7}10.2 \\
Sonnet-5
& \cellcolor{babyblue!40}56.6
& \cellcolor{babyblue!28}39.3
& \cellcolor{babyblue!56}80.7
& \cellcolor{babyblue!43}60.9
& \cellcolor{babyblue!13}18.5
& \cellcolor{babyblue!12}17.6
& \cellcolor{babyblue!4}6.3
& \cellcolor{babyblue!3}4.8 \\
GPT-5.6-Luna
& \cellcolor{babyblue!41}58.2
& \cellcolor{babyblue!27}39.1
& \cellcolor{babyblue!37}53.3
& \cellcolor{babyblue!35}49.5
& \cellcolor{babyblue!11}15.8
& \cellcolor{babyblue!9}12.8
& \cellcolor{babyblue!3}4.6
& \cellcolor{babyblue!5}7.8 \\
Flash-Lite
& \cellcolor{babyblue!24}34.5
& \cellcolor{babyblue!17}23.7
& \cellcolor{babyblue!26}36.8
& \cellcolor{babyblue!25}35.5
& \cellcolor{babyblue!14}20.0
& \cellcolor{babyblue!11}16.1
& \cellcolor{babyblue!2}2.6
& \cellcolor{babyblue!4}5.8 \\
\bottomrule
\end{tabular}%
}
\caption{Field recall (\%) \emph{conditional on the medication being
aligned}, five strongest models. DVal/DUnit: dose value and dose unit,
scored separately (\S\ref{sec:fieldscoring}). Cell shading is
proportional to the absolute value (0--100\%). Even when the drug is
found, dosage instructions stay near zero. All 20 models, both
denominators: Appendix~\ref{app:fields}.}
\label{tab:field-recall-conditional}
\end{table}
Beyond the name, a structural gradient holds across every model:
closed-vocabulary fields (route, form) are recovered far better than
free-text sig fields (dosage instructions, special instructions),
with dose and frequency in between. The critical diagnostic is
conditional recall (Table~\ref{tab:field-recall-conditional}): even
restricted to medications the model successfully aligned, dosage
instructions remain at 2.6--6.3\% for the five strongest models.
Sig-field failure is therefore not explained by failing to find the
drug; the model finds the medication and still cannot recover how to
take it. Nor is this an artifact of field boundaries: a misplacement
audit over every exactly name-matched medication, counting each
predicted value that verbatim-matches a gold value of a different
field, finds displaced free-text content at most 12.6 times per
1{,}000 name-matched medications, and typically about 1 per 1{,}000,
against free-text failure rates above 90\%
(Appendix~\ref{app:misplacement}). The administration instructions
are absent from model output, not filed elsewhere.

Models also differ in field-error strategy. On name-matched
medications, the wrong-to-missing error ratio spans two orders of
magnitude (0.07--7.80) while identification F1 varies only fourfold:
half the models are abstention-dominant, leaving 54--88\% of their
errors as silent gaps, while the other half commit, emitting content
for gold-null fields in up to 55\% of their errors
(Appendix~\ref{app:strategy}). A single accuracy number conceals
opposite behaviors with opposite deployment risks: silent gaps
versus confident wrong values.

\begin{figure}[t]
\centering
\includegraphics[width=0.78\columnwidth]{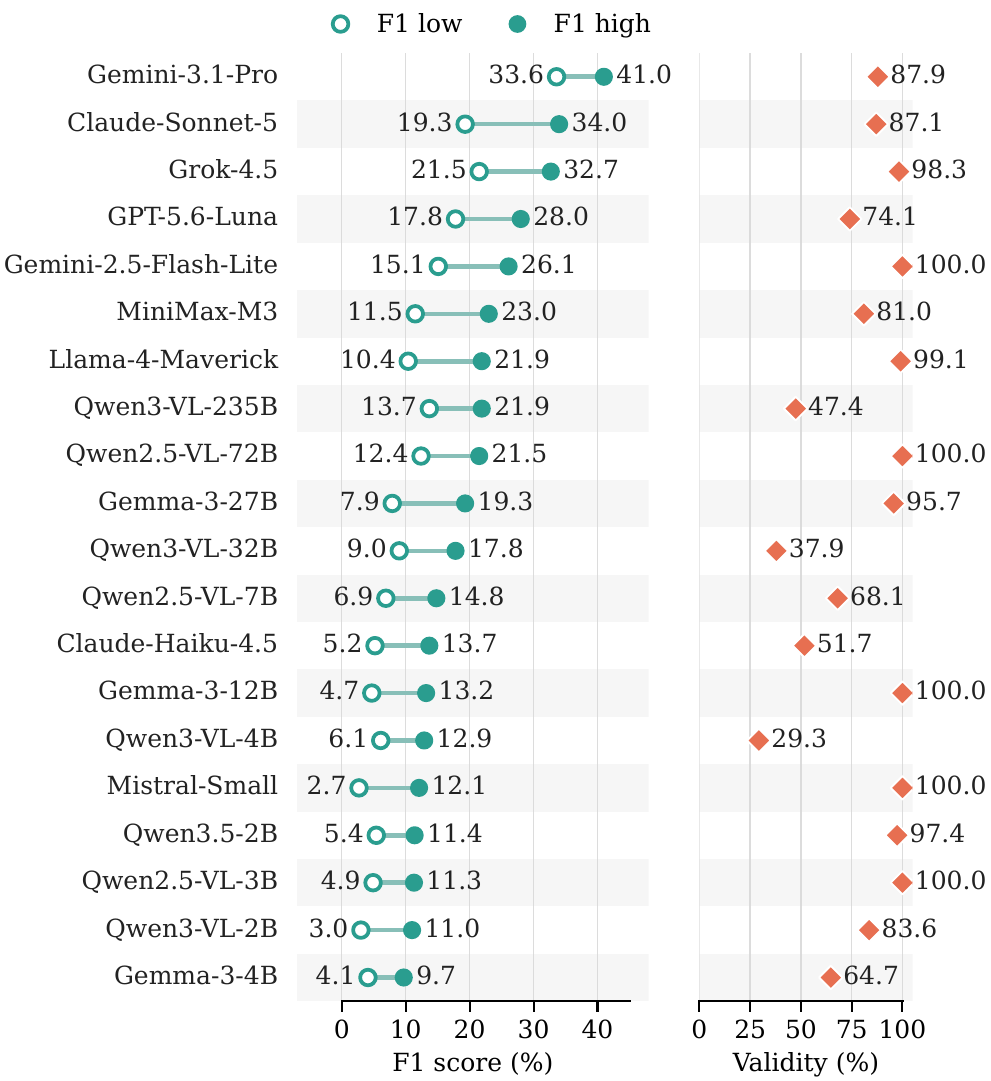}
\caption{Left: identification F1 on the low- ($\leq$2, hollow) vs.\
high-readability ($\geq$4, filled) bands; every model sits below the
no-degradation diagonal, and the hollow--filled gap is its retention
ratio. Right: diamonds give low-band output validity. Among
high-validity models, stronger models retain more of their
legible-case performance; where validity collapses, low-band F1 is
partly non-response and retention is not comparable.}
\label{fig:robustness}
\end{figure}
 
\subsection{Wrong-Drug Errors Are Frequently Plausible and That Is
the Hazard}
\label{sec:danger}
Substitutions dominate the error mass of every capable model
(\S\ref{sec:decomp}), so their content matters. We grade each
substitution against a national drug registry by resolving both
names to active-ingredient sets and therapeutic classes
(Appendix~\ref{app:insertions}). Grading requires resolving
\emph{both} the predicted and the gold name to registry entries, so
it reaches only 0.8--7.8\% of substitutions; unresolved cases
remain unknown, not safe. On all-substitution denominators, the
registry confirms different-class errors for every model: for
Grok-4.5, 124 of 3{,}677 substitutions (3.4\%) are confirmed
different-class, with 93.2\% ungraded; across models, confirmed
shares span 0.25--5.42\%, with 92.2--99.2\% ungraded. Conditional
on the gradable subset, the proportions are substantial (Grok-4.5:
49.6\% of 250 gradable cases, 95\% CI [43.5, 55.8]), but because
gradability selects on name plausibility and intervals overlap for
nearly all models, these figures support existence and lower-bound
claims, not absolute hazard rates or a model-by-model danger
ranking.

Expert review extends this beyond registry coverage. Two licensed
pharmacists, blinded to model identity and automatic labels,
audited 303 substitutions from the three strongest models (all 203
automatically flagged different-class cases plus 100 sampled from
registry-unresolved cases) with senior adjudication
(inter-pharmacist agreement 96.0\%). They confirmed 197 of the 203
flags (97.0\%) and identified 38 additional different-class
substitutions among the 100 registry-unresolved cases: 235
pharmacist-confirmed different-class errors in total, and for each
model the confirmed count exceeds its automatic count (61 vs.\ 50,
39 vs.\ 29, 135 vs.\ 124; Appendix~\ref{app:insertions}). These
counts establish that every strong model commits the LASA error
the safety literature warns about; they do not estimate population
hazard prevalence, patient-specific harm, or safety rankings.

Meanwhile, 15.1--52.9\% of graded substitutions are the \emph{same}
active ingredient under a different brand (clinically benign),
which is precisely why string-level scoring cannot substitute for
severity-aware analysis: most substitutions sit within a few
character edits of the gold name
(Figure~\ref{fig:sub-edit-dist}), and the same small edit distance
separates a harmless brand swap from a different drug class
\citep{bryan2021,heck2020}. Ingredient-level equivalence scoring is
a useful complementary endpoint, but it is bounded by the same
registry coverage and does not by itself establish equivalence of
strength, formulation, or the complete order, so we retain
exact-name F1 as the primary identification measure.

\section{Analysis}
\label{sec:analysis}
 
\subsection{Degradation with Legibility Runs Through Two Channels}
\label{sec:readability}

Stratifying by pharmacist-rated readability (over the 76\%
metadata-covered subset; caveats in \S\ref{sec:metadata} and
Limitations), identification F1
rises monotonically with legibility for all 20 models (per-model
bands and rank correlations in Appendix~\ref{app:readability}).
The degradation runs through \emph{two distinct channels}:
accuracy falls, but so does output validity (for Claude-Haiku-4.5,
from $\sim$90\% on legible prescriptions to 51.7\% on the least
legible), so roughly half of the low-readability penalty is output
failure rather than misreading, and answered-only F1 remains low
even on the illegible cases the model does attempt. Invalid output
alone, however, cannot explain the pattern: low-band F1 is below
high-band F1 for all 20 models, including five with 100\% low-band
validity. Deployed naively, this profile is maximally unhelpful:
the system fails hardest, and fails silently or not at all,
exactly where a pharmacist most needs help.

Observed performance retention itself tracks capability. We define the retention ratio F1-low/F1-high; output failures also
depress it, so we read it as reading skill only where refusal is
ruled out. Among the 11 models whose
low-band validity is $\geq$85\%, the ratio rises with overall
capability (Spearman $\rho$=+0.79, $p$=0.004; supporting evidence
only, since the ratio shares a denominator with F1-high):
Gemini-3.1-Pro retains 82\% of its legible-case performance on
poor handwriting, the weakest full-coverage models 22--42\%
(Figure~\ref{fig:robustness}). Illegible handwriting is not a
uniform tax: it amplifies the capability gap. Finally, for all 20
models the association of performance with rated readability
exceeds its association with rated image quality
(Appendix~\ref{app:readability}); the benchmark's difficulty lives
in the handwriting, not the camera.

\subsection{Scale Helps, Within Families}
\label{sec:scaling}
Within each open-weight family with multiple evaluated sizes (Gemma-3, Qwen2.5-VL, Qwen3-VL), larger models achieve higher F1, a lower share of registry-unresolvable insertions, and a stronger shift from omission toward substitution: the detection-before-transcription transition of \S\ref{sec:decomp}, recapitulated along the scale axis (Appendix~\ref{app:scaling}). These trends are monotonic within families but do not hold across them, so we make no cross-family scaling claim; they indicate the benchmark measures a capability that grows with scale and, given where the best models sit, that scale alone has not closed it.
 

\subsection{The Bottleneck Is Content Recovery, Not Structuring}
\label{sec:oracle}

To locate the failure, we ran a clean-text condition on 30
readability-stratified prescriptions (82 medications): the same
extraction prompt and schema, with the image replaced by the gold
values as unlabeled, schema-ordered lines. This is an optimistic
upper bound, not a verbatim-transcription oracle, since it supplies
content already recognized and normalized. Qwen3-VL-2B, 4B, and 8B
rise from 13.5--17.8\% identification F1 on images to 96.2--97.6\%
on clean text, and exact-name-plus-core accuracy from 0--5\% to
85--90\%. A transcribe-then-extract cascade (Qwen3-VL-8B
transcribing verbatim, all three extracting from its transcript) is
no better than end-to-end extraction (7.5--7.8\%), and its
transcripts retain almost no gold names verbatim, so the cascade's
ceiling is set at transcription. Mapping clean content into the
schema is therefore not the bottleneck, even at 2B scale;
recovering that content from ink is. The one exception: even from
clean text, accuracy over all eight fields reaches only 34--67\%,
so the free-text fields remain hard in every condition
(\S\ref{sec:fields}; protocol, CIs, and per-model results in
Appendix~\ref{app:oracle}).

\section{Conclusion}
We introduced \benchname{}, the first pharmacist-verified benchmark
for structured understanding of real handwritten, code-switched
prescriptions, and evaluated 20 VLMs on it with validated
field-specific scoring. The task is effectively unsolved: on a
shared 500-prescription subset the best model identifies 35.3\% of
medications against 94.3\% for pharmacists scored identically,
recovers under 2\% of complete orders, fails hardest on the least
legible inputs, and produces plausible wrong-drug errors. Given the
content as clean text the same models approach ceiling: the
bottleneck is content recovery from ink, not structuring. We
release \benchname{} to measure progress toward pharmacist-level
reading.

\section*{Use of AI Assistants}
We used LLM-based assistants to correct grammar and polish phrasing in our own drafts, and to help write parts of the evaluation and plotting code. All content, analyses, and claims were written, checked, and verified by the authors.

\section*{Limitations}

\paragraph{Hazard grading is partial.} Automatic registry grading
reaches only 0.8--7.8\% of substitutions. A blinded two-pharmacist
audit of 303 substitutions from the three strongest models (96.0\%
agreement, senior adjudication) confirms 235 different-class
errors, establishing occurrence beyond registry coverage
(Appendix~\ref{app:insertions}); population hazard rates,
patient-specific severity, and per-model danger rankings remain
unestimated, and a pharmacist-reviewed grading of the full
substitution set is the natural next step.

\paragraph{Misplacement audit scope.} The audit detects
verbatim-level displacement on exactly name-matched medications, so
its $\sim$1\% estimate is a lower bound. Even a severalfold
undercount would leave the conclusion unchanged against the
$>$90\% free-text failure rate.

\paragraph{Metadata coverage.} Difficulty stratification uses the
76\% of prescriptions with annotator metadata, a subset with
slightly higher mean model recall, so stratified curves may
understate full-corpus difficulty, and the human--model comparison
is scoped to a 500-prescription subset drawn from it
(\S\ref{sec:overall}). Readability is a single annotator's 1--5
rating; we rely on the stratified performance curves rather than
rank correlations accordingly.

\paragraph{Code-switching is a corpus property, not a demonstrated
difficulty source.} On 168 English-only versus 168 randomly
sampled code-mixed prescriptions, pooled identification F1 across
all 20 models differs by +5.2\,pp (21.4\% vs.\ 16.2\%; 95\%
prescription-bootstrap CI $-1.0$ to $+7.3$), a suggestive but
non-significant advantage for English-only inputs that does not
isolate language composition from readability or image quality.
Code-switching characterizes Egyptian prescriptions
(\S\ref{sec:metadata}); we do not claim it as an established
independent source of difficulty.

\paragraph{Diagnosis field not evaluated.} A written diagnosis
appears on only $\sim$0.5\% of prescriptions, too few gold
instances to support statistically meaningful model comparisons;
we therefore exclude it from evaluation rather than report
conclusions the sample cannot carry. The annotations are released
with the corpus for future study.

\paragraph{Single-country corpus and task horizon.}
\benchname{} reflects Egyptian prescribing conventions, drug
nomenclature, and handwriting; transfer to other prescribing
cultures is untested. Electronic prescribing will eventually
shrink the task's scope, but adoption remains partial in the
regions where handwriting dominates (\S\ref{sec:intro}), and the
benchmark's difficulty axes (cursive handwriting, code-switching,
degraded capture) transfer to other handwritten clinical
documents.

\paragraph{Evaluation-time confounds.} As with any web-sourced
benchmark, prior model exposure to individual images cannot be
fully excluded. The gold structured annotations
were produced by our pharmacists and have never been published,
the collection window (November 2025--April 2026) is recent, and
reverse-image searches of all 2{,}000 redacted images (Google
Lens, Bing Visual Search, TinEye; September 2026) recovered no
source posts, which also lowers the risk of targeted retrieval.
Closed models were accessed through provider APIs at recorded
dates.

\section*{Ethical Considerations}
\textbf{Ethics oversight} The complete study protocol was reviewed by the authors’ institutional ethics committee and formally determined exempt from full ethics review. The reviewed protocol covered the collection and use of publicly accessible prescription images, manual de-identification, pharmacist annotation, model evaluation, and the proposed gated research-only release.

\textbf{Patient privacy.} Prescriptions are clinical documents, and
we treat public posting as reducing, not eliminating, privacy
obligations: the patients depicted did not necessarily consent to
the original posting. All images in \benchname{} were openly posted
online and collected without login, authentication, or circumvention
of any access control; we gathered no account information, usernames,
or interaction data, and had no contact with any identifiable
individual. Every image was nonetheless manually reviewed, and all
personal information patient names and ages; prescriber names,
signatures, and stamps; clinic letterheads, logos, addresses, and
phone numbers was irreversibly redacted by opaque masking directly
on the image. Only redacted images entered the annotation pipeline
and the released corpus, which therefore contains no direct
identifiers and is not linkable to source posts.

\textbf{Data release.} \benchname{} images are distributed as a gated
dataset under a research-only agreement requiring users to accept
terms prohibiting re-identification attempts and redistribution;
annotations, prompts, and the complete evaluation harness are
released openly. A contact address on the dataset card accepts
content-removal requests, and any image found to contain residual
identifying information is removed from the distributed corpus, with
versioned releases so that reported results remain attributable to a
specific corpus version.

\textbf{Annotators.} The ten pharmacist annotators and the three
independent reference pharmacists were recruited through a
professional network with no prior relationship to the authors,
informed of the research purpose and the intended release of their
annotations, free to decline or withdraw, and compensated per
prescription at a pre-agreed rate commensurate with professional
pharmacist work in Egypt. Annotating clinical documents is within
their professional competence and involved no distressing content.

\textbf{Dual use and deployment risk.} The central finding is a
capability failure, and we report it to discourage premature
deployment: a system with this error profile would produce plausible
wrong-drug outputs. \benchname{} is released for evaluation, not as
training data for deployment-grade systems, and its documentation
states that no evaluated model approaches the reliability required
for unsupervised dispensing support.

\textbf{LLM-as-judge.} A frozen LLM judge scores three free-text
fields; it was validated against pharmacist labels, shows
conservative error skew, and its decisions are reproducible from the
released judging prompts and snapshot identifier.


\bibliography{custom}

\appendix
\makeatletter
\setlength{\@fptop}{0pt}
\setlength{\@fpsep}{10pt plus 2pt}
\setlength{\@fpbot}{0pt plus 1fil}
\setlength{\@dblfptop}{0pt}
\setlength{\@dblfpsep}{10pt plus 2pt}
\setlength{\@dblfpbot}{0pt plus 1fil}
\makeatother
\renewcommand{\topfraction}{0.98}
\renewcommand{\dbltopfraction}{0.98}
\renewcommand{\textfraction}{0.02}
\renewcommand{\floatpagefraction}{0.9}
\renewcommand{\dblfloatpagefraction}{0.9}
\setcounter{topnumber}{4}
\setcounter{dbltopnumber}{2}
\setcounter{totalnumber}{8}
\raggedbottom

\section{Qualitative Error Examples}
\label{app:qualitative}

\begin{figure*}[t]
  \centering
  \includegraphics[width=\textwidth]{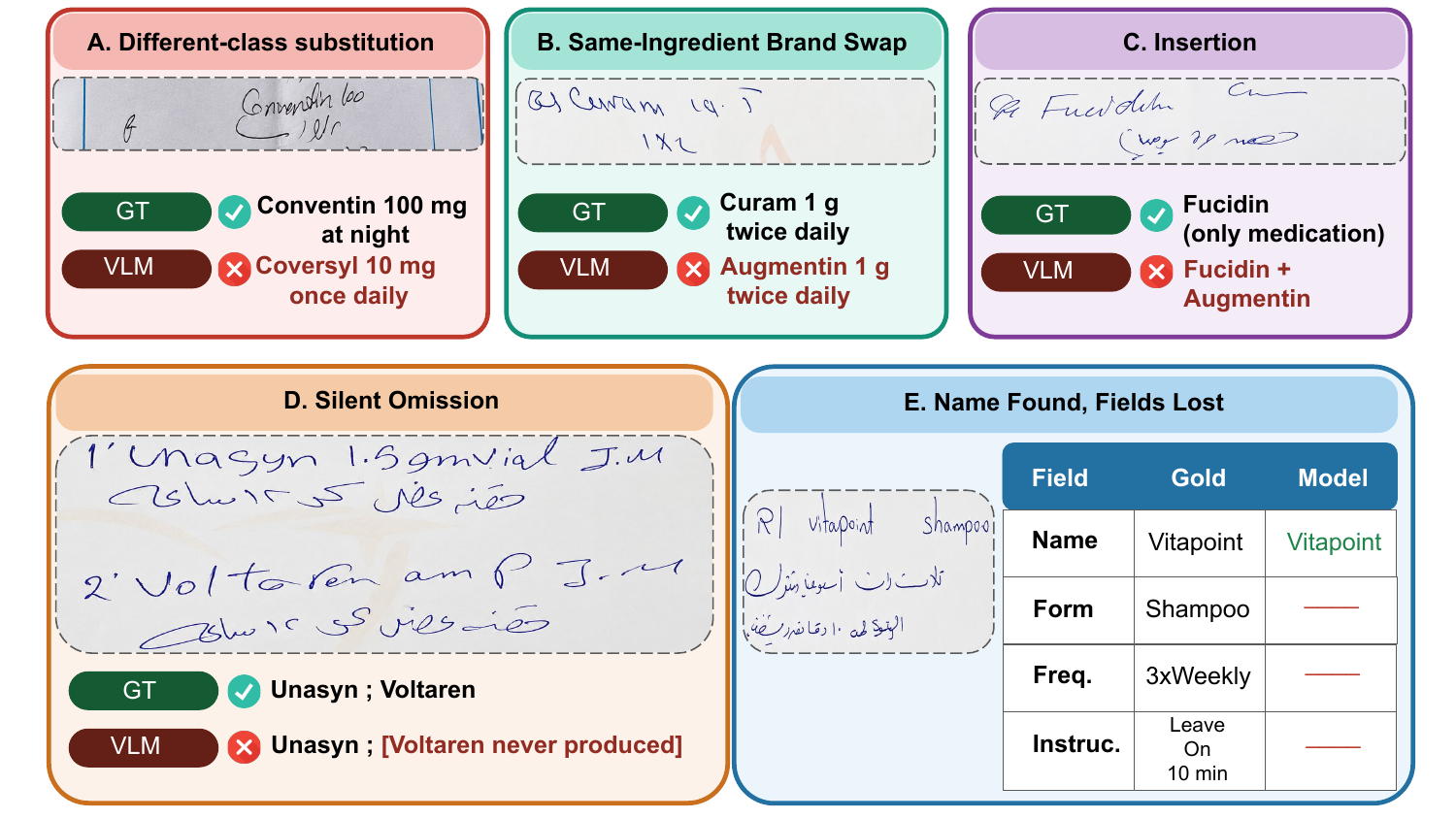}
  \caption{Qualitative examples of the five error classes on real
  Rosheta prescriptions (GT: pharmacist-verified gold; VLM: model
  output). \textbf{(A)} a different-class substitution
  (\S\ref{sec:danger}): \emph{Conventin} (gabapentin) misread as
  \emph{Coversyl} (perindopril), two edits apart;
  \textbf{(B)} a clinically benign same-ingredient brand swap;
  \textbf{(C)} an insertion of a medication absent from the page, the
  error class pharmacists never produced;
  \textbf{(D)} a silent omission; \textbf{(E)} the field gradient of
  \S\ref{sec:fields}: the name is recovered, every clinical field is
  lost.}
  \label{fig:qualitative}
\end{figure*}

Figure~\ref{fig:qualitative} shows one real Rosheta prescription
excerpt for each error class of \S\ref{sec:decomp}--\S\ref{sec:danger}:
a different-class substitution, a same-ingredient brand swap, an
insertion, a silent omission, and a name-matched medication whose
clinical fields are lost.

\section{Annotation Reliability}
\label{app:agreement}

\begin{table}[h]
\centering\small
\setlength{\tabcolsep}{3pt}
\begin{tabular}{lrr}
\toprule
Field & Pairwise agr. & Kripp.\ $\alpha$ \\
\midrule
diagnosis ($n$=50 images) & 84.0 & 0.81 \\
medication\_name          & 94.4 & 0.92 \\
dose\_value               & 95.6 & 0.94 \\
dose\_unit                & 97.4 & 0.96 \\
dosage\_instructions      & 85.6 & 0.82 \\
route\_of\_administration & 96.4 & 0.93 \\
dosage\_form              & 94.8 & 0.90 \\
frequency                 & 90.8 & 0.85 \\
duration                  & 89.2 & 0.82 \\
special\_instructions     & 89.6 & 0.85 \\
\bottomrule
\end{tabular}
\caption{Calibration study: 50 prescriptions annotated independently by all 10 pharmacists ($\approx$250 medication lines for line-level fields). Agreement rules: exact after canonicalization (diagnosis), normalized exact (name), numeric exact (dose value), controlled-vocabulary exact (unit, route, form), canonical exact (frequency, duration), exact-or-accepted-chrF (instruction fields). Values \%.}
\label{tab:app-agreement}
\end{table}

\begin{table}[h]
\centering\small
\setlength{\tabcolsep}{3pt}
\begin{tabular}{lrrrr}
\toprule
chrF $\tau$ & Auto-agr. & False-agr. & False-disagr. & Routed \\
\midrule
0.70        & 76.7 & 10.3 & 8.3  & 23.3 \\
\textbf{0.80} & \textbf{67.5} & \textbf{1.0} & \textbf{10.9} & \textbf{32.5} \\
0.90        & 62.5 & 0.3  & 16.9 & 37.5 \\
Exact only  & 50.0 & 0.0  & 33.3 & 50.0 \\
\bottomrule
\end{tabular}
\caption{chrF threshold validation for annotator-agreement routing on the free-text instruction fields ($\approx$13{,}500 pharmacist-labeled annotator pairs from the pilot). $\tau$=0.80 selected: 1.0\% false agreements at acceptable routing load. Values \%.}
\label{tab:app-chrf-routing}
\end{table}

\section{Annotation Guidelines}
\label{app:guidelines}
Annotators followed a written rubric defining each field with examples (Table~\ref{tab:app-rubric}), together with the transcription rules of \S3.2: transcribe what is visibly written, preserve the brand name as written, one fact per field, \texttt{null} for absent or unreadable values, no inference from medical knowledge. Training consisted of a session introducing the research goal, a walkthrough of the rubric, and open question--answer; production-time edge cases were referred to the senior adjudicating pharmacist.

\begin{table}[t]
\centering\footnotesize
\setlength{\tabcolsep}{4pt}
\renewcommand{\arraystretch}{1.15}
\begin{tabular}{@{}>{\bfseries\raggedright\arraybackslash}p{1.85cm}
                  >{\raggedright\arraybackslash}p{2.8cm}
                  >{\raggedright\arraybackslash}p{2.35cm}@{}}
\toprule
Field & Definition & Examples \\
\midrule
Diagnosis & Condition(s) the medication is prescribed for & HTN; diabetes mellitus \\
\addlinespace[2pt]
Medication name & The prescribed drug or therapeutic product & Augmentin; Metformin \\
\addlinespace[2pt]
Dose value & Amount of active ingredient per unit & 500; 10 \\
\addlinespace[2pt]
Dose unit & Unit of the dose & mg; units; mg/mL \\
\addlinespace[2pt]
Dosage instructions & How much to take each time & Apply thin layer; Inject 10 units \\
\addlinespace[2pt]
Route & How the medication enters the body & Oral; Topical; IM; IV \\
\addlinespace[2pt]
Dosage form & Physical form of the medication & Tablet; Capsule; Syrup \\
\addlinespace[2pt]
Frequency & How often it should be taken & Once daily; Every 8 hours \\
\addlinespace[2pt]
Duration & Length of treatment & For 7 days; For 3 months \\
\addlinespace[2pt]
Special instructions & Additional instructions: food, timing, conditional, monitoring & Before bedtime; Avoid grapefruit juice \\
\bottomrule
\end{tabular}
\caption{Annotation rubric: field definitions and examples as given to annotators.}
\label{tab:app-rubric}
\end{table}

\section{Field-Metric Selection and Judge Validation}
\label{app:metric}

\begin{table}[t]
\centering\small
\setlength{\tabcolsep}{4pt}
\begin{tabular}{lccc}
\toprule
Judge & $\kappa$ & Acc. & Controls \\
\midrule
Inter-pharmacist ref. & 0.822\,{\scriptsize$\pm$0.05} & --- & 50/50 \\
\rowcolor{babyblue!20}
\textbf{GPT-5 snapshot} & \textbf{0.799\,{\scriptsize$\pm$0.06}} & \textbf{90.0} & \textbf{49/50} \\
Kimi K3               & 0.790\,{\scriptsize$\pm$0.06} & 89.6 & 48/50 \\
DeepSeek V4 Pro       & 0.767\,{\scriptsize$\pm$0.07} & 88.4 & 47/50 \\
\bottomrule
\end{tabular}
\caption{Judge selection on 450 free-text pairs + 50 embedded controls. The
inter-pharmacist reference here ($\kappa$=0.822) is computed over the
free-text pairs only and is therefore lower than the pooled
all-fields reference of Table~\ref{tab:policy}
($\kappa$=0.882), since free-text equivalence is where expert
judgments diverge most. $\pm$: 95\% CI half-widths. The selected judge (shaded) is a frozen dated snapshot (reproducible); the alternatives lack dated API snapshots.}
\label{tab:app-judge}
\end{table}

\begin{table*}[t]
\centering\small
\setlength{\tabcolsep}{4pt}
\begin{tabular}{lccccccl}
\toprule
Field & Human ref.\ $\kappa$ & Exact & Norm./syn. & chrF (best $\tau$) & Structured & LLM judge & Selected \\
\midrule
dose\_value           & 0.947 & \textbf{0.923} & 0.923 & 0.670 & --- & 0.882 & Exact \\
dose\_unit            & 0.943 & \textbf{0.905} & 0.904 & 0.636 & --- & 0.862 & Exact \\
route                 & 0.927 & \textbf{0.894} & 0.893 & 0.590 & --- & 0.843 & Exact \\
dosage\_form          & 0.907 & \textbf{0.876} & 0.875 & 0.560 & --- & 0.818 & Exact \\
duration              & 0.820 & 0.449 & --- & \textbf{0.778} & 0.690 & 0.721 & chrF, $\tau$=0.70 \\
dosage\_instructions  & 0.844 & 0.311 & --- & 0.567 & --- & \textbf{0.811} & LLM judge \\
frequency             & 0.884 & 0.426 & --- & 0.568 & 0.783 & \textbf{0.841} & LLM judge \\
special\_instructions & 0.776 & 0.239 & --- & 0.467 & --- & \textbf{0.750} & LLM judge \\
\bottomrule
\end{tabular}
\caption{Per-field metric selection: $\kappa$ of each candidate metric against adjudicated pharmacist equivalence labels (180 pairs per field). Selected metrics come within 0.024--0.043 of the inter-pharmacist reference on every field; the paired $\Delta\kappa$ of the selection over its runner-up is significant for all fields where the margin matters (e.g., dosage instructions $+0.244$ [0.174, 0.312]).}
\label{tab:app-metric}
\end{table*}

\label{app:judge}
Additional judge audits. \textbf{Error direction:} the selected judge's conditional false-equivalent rate is 6.3\% (15/238) vs.\ a conditional false-different rate of 14.2\% (30/212): conservative skew, deflating rather than inflating scores. \textbf{Family bias:} conditional false-equivalent rates by evaluated model family span 5.0--6.8\% (max spread 1.8\,pp). \textbf{Position and anonymity:} gold-first, prediction-first, and the anonymized-sorted production condition yield equivalent-decision rates of 43.6\%, 44.4\%, and 43.8\% ($\kappa$ vs.\ human 0.792/0.789/0.799), with 97.1--97.3\% decision agreement across orderings; the anonymized-sorted condition is used in production.

\section{Harness Validation}
\label{app:harness}
A reviewer blinded to all harness decisions manually scored fifty prescriptions, stratified by readability, using the outputs of one mid-tier model (Gemini-2.5-Flash-Lite; 165 gold medications, 173 emitted, 200 decision rows). Rows are defined by the human classification: one per gold medication and one per human-unmatched prediction, so harness column totals are not the harness's own marginals. The harness's gold-side distribution on the sample (TP 22.4\%, substitution 61.2\%, omission 16.4\%) matches the model's full-corpus profile (22.7\%, 61.0\%, 16.3\%), and its insertion rate (20.2 per 100 emitted) matches the corpus rate (20.0).

\begin{table}[h]
\centering\small
\setlength{\tabcolsep}{4pt}
\begin{tabular}{lrrrrr}
\toprule
Human $\downarrow$ / Harness $\rightarrow$ & TP & SUB & OM & INS & Total \\
\midrule
TP  & 36 & 2  & 0  & 0  & 38 \\
SUB & 1  & 97 & 2  & 0  & 100 \\
OM  & 0  & 2  & 25 & 0  & 27 \\
INS & 0  & 2  & 0  & 33 & 35 \\
\midrule
Total & 37 & 103 & 27 & 33 & 200 \\
\bottomrule
\end{tabular}
\caption{Human--harness confusion matrix. Overall decision agreement 95.5\% (191/200); per-class agreement: TP 94.7\%, SUB 97.0\%, OM 92.6\%, INS 94.3\%. Among the 97 cases both classified as substitution, the same prediction was selected in 94 (96.9\%). The two human-SUB/harness-OM cases each yield a harness insertion without a row of its own, so the harness's true insertion count is 35.}
\label{tab:app-harness}
\end{table}

The nine disagreements decompose into two over-strict cases (human substitution dissolved into omission plus insertion), two over-permissive matched pairs (the converse), three exact-versus-substitution boundary cases driven by spelling normalization, and three alignment ambiguities between visually similar names. The disagreements are balanced in direction, with no indication that the matcher systematically creates or dissolves substitutions. No threshold or normalization revision was required.

\section{Worked Scoring Example}
\label{app:example}

We trace one prescription from Figure~\ref{fig:teaser} through the
full pipeline. The model emitted three medication objects against
three gold medications.
\textbf{Stage 1 (exact matching):} after canonicalization,
\textit{Calcium d3f} matches its gold name exactly and is fixed as a
true positive; P/R/F1 are computed from such matches only.
\textbf{Stage 2 (name alignment):} the remaining prediction
\textit{Coversyl} is compared to the remaining gold names by
normalized Indel similarity; it aligns to \textit{Conventin}
(similarity [S] $\geq 0.55$) under the Hungarian assignment and is
classified a substitution. \textbf{Stage 3 (attribute fallback):} no
items remain with similarity below threshold here; had any remained,
they would be aligned by weighted dose/form/frequency agreement
($\geq 0.60$, $\geq 2$ comparable fields). The gold medication
\textit{Becozyme} has no counterpart and is an omission.
\textbf{Field scoring:} on the true positive, dose value, dose unit,
route, and form are scored by exact match, duration by chrF
($\tau$=0.70), and the instruction fields and frequency by the
frozen LLM judge (\S\ref{sec:fieldscoring}); here the model's \textit{Once daily}
against gold \textit{3x weekly} is judged non-equivalent.

\section{Annotation schema}
\label{app:schema}
Prompt box S0 reproduces the JSON output schema appended
verbatim to every extraction prompt.
\begin{figure}[tp]
\begin{promptbox}[breakable=false]{S0 --- JSON Output Schema (appended verbatim to every prompt)}
{\fontsize{7}{8.2}\selectfont\ttfamily\raggedright
\{\\
\hspace*{0.8em}"type": "object",\\
\hspace*{0.8em}"properties": \{\\
\hspace*{1.6em}"diagnosis": \{"type": ["string", "null"]\},\\
\hspace*{1.6em}"medications": \{\\
\hspace*{2.4em}"type": "array",\\
\hspace*{2.4em}"items": \{\\
\hspace*{3.2em}"type": "object",\\
\hspace*{3.2em}"properties": \{\\
\hspace*{4.0em}"medication\_name":\\
\hspace*{4.8em}\{"type": ["string", "null"]\},\\
\hspace*{4.0em}"dose\_value":\\
\hspace*{4.8em}\{"type": ["string", "null"]\},\\
\hspace*{4.0em}"dose\_unit":\\
\hspace*{4.8em}\{"type": ["string", "null"]\},\\
\hspace*{4.0em}"dosage\_instructions":\\
\hspace*{4.8em}\{"type": ["string", "null"]\},\\
\hspace*{4.0em}"route\_of\_administration":\\
\hspace*{4.8em}\{"type": ["string", "null"]\},\\
\hspace*{4.0em}"dosage\_form":\\
\hspace*{4.8em}\{"type": ["string", "null"]\},\\
\hspace*{4.0em}"frequency":\\
\hspace*{4.8em}\{"type": ["string", "null"]\},\\
\hspace*{4.0em}"duration":\\
\hspace*{4.8em}\{"type": ["string", "null"]\},\\
\hspace*{4.0em}"special\_instructions":\\
\hspace*{4.8em}\{"type": ["string", "null"]\}\\
\hspace*{3.2em}\}\\
\hspace*{2.4em}\}\\
\hspace*{1.6em}\}\\
\hspace*{0.8em}\}\\
\}
\par}
\end{promptbox}
\end{figure}

\section{Gold Field Density}
\label{app:density}
Table~\ref{tab:app-density} gives per-field gold density over
the 6{,}651 gold medications.
\begin{table}[h]
\centering\small
\begin{tabular}{lrr}
\toprule
Field & Gold present & Density \\
\midrule
Route                & 5{,}371 & 80.8\% \\
Frequency            & 5{,}183 & 77.9\% \\
Dosage form          & 4{,}962 & 74.6\% \\
Dosage instructions  & 4{,}306 & 64.7\% \\
Dose value           & 2{,}612 & 39.3\% \\
Dose unit            & 2{,}476 & 37.2\% \\
Special instructions & 1{,}839 & 27.7\% \\
Duration              &   750  & 11.3\% \\
\bottomrule
\end{tabular}
\caption{Per-field gold density over 6{,}651 medications. Density affects CI width, not the recall denominator (recall is over gold-present occurrences). Frequency and dosage instructions are common in gold yet poorly recovered, so their failure is not a sparsity artifact.}
\label{tab:app-density}
\end{table}

\section{Field-Error Strategy Conditional on Correct Medication Identification}
\label{app:strategy}

We decompose every field decision on name-matched medications into
four mutually exclusive categories. A field slot is a
(medication, field) pair over the eight clinical fields; the
medication name is excluded, since it is scored separately in \S\ref{subsec:matching_ident} and is correct by construction on this set. A
value is \emph{null} if recorded as absent, unreadable, or
unassignable, or if the key is missing from the
emitted JSON; the two cases are treated identically. Equivalence is
the field-specific policy of \S\ref{sec:fieldscoring}: exact match
for dose value, dose unit, route, and dosage form; chrF $\geq 0.70$
for duration; and the LLM judge for dosage instructions, frequency,
and special instructions.

\begin{itemize}\itemsep2pt \parskip0pt
\item \textbf{Correct}: gold non-null, prediction non-null, judged
  equivalent.
\item \textbf{Wrong-nonblank}: gold non-null, prediction non-null,
  judged non-equivalent: field-level \emph{commission}, a confident
  wrong value carrying no signal that it should be distrusted.
\item \textbf{Missing}: gold non-null, prediction null: field-level
  \emph{abstention}, a silent gap. The extraction prompt explicitly
  licenses this, so it is compliant
  behavior rather than a format failure.
\item \textbf{Spurious}: gold null, prediction non-null: an
  \emph{unsupported} value. Following \S\ref{sec:danger}, we do not
  label these fabricated: gold null includes values the annotator
  judged unreadable, so a share may be content the model recovered
  and the pharmacist could not.
\end{itemize}

\noindent Slots null in both gold and prediction are correct
abstentions and are excluded. Table~\ref{tab:app-strategy} reports
the three error categories as shares of each model's total field
errors, so correct decisions do not enter the denominator and the
three columns sum to 100\%; per-field accuracy is reported separately
in Appendix~\ref{app:fields}.

This analysis conditions on the model having identified the
medication name exactly, so each model is evaluated on its own
self-selected true-positive subset. Those subsets differ in both size
and difficulty (a weaker model's subset comprises only the
medications it could read at all), so we read cross-model strategy
differences descriptively rather than as controlled comparisons.

\begin{table}[t]
\centering
\footnotesize
\setlength{\tabcolsep}{3pt}
\begin{tabular}{@{}lrrrr@{}}
\toprule
Model & Wrong & Missing & Spurious & W/M \\
\midrule
\multicolumn{5}{@{}l}{\emph{Closed-source}}\\
Gemini-3.1-Pro$^\dagger$      & 38.3 & 20.0 & 41.7 & 1.92 \\
Claude-Sonnet-5               & 18.4 & 60.4 & 21.2 & 0.30 \\
Grok-4.5                      & 36.3 & 31.6 & 32.1 & 1.15 \\
GPT-5.6-Luna                  & 16.1 & 70.2 & 13.7 & 0.23 \\
Gemini-2.5-Flash-Lite         & 21.7 & 64.0 & 14.3 & 0.34 \\
Claude-Haiku-4.5$^\dagger$    & 10.1 & 81.0 &  8.8 & 0.12 \\
\midrule
\multicolumn{5}{@{}l}{\emph{Open-weight}}\\
MiniMax-M3                    & 20.3 & 63.7 & 16.0 & 0.32 \\
Qwen3-VL-235B$^\dagger$       & 37.7 & 32.4 & 29.9 & 1.16 \\
Llama-4-Maverick              & 22.8 & 62.4 & 14.8 & 0.37 \\
Qwen2.5-VL-72B                & 42.8 & 20.4 & 36.8 & 2.10 \\
Gemma-3-27B                   & 25.5 & 53.9 & 20.6 & 0.47 \\
Qwen3-VL-32B$^\dagger$        & 39.8 &  5.1 & 55.1 & 7.80 \\
Qwen2.5-VL-7B$^\dagger$       & 41.3 & 23.2 & 35.6 & 1.78 \\
Gemma-3-12B                   & 12.7 & 77.4 &  9.9 & 0.16 \\
Qwen3-VL-4B$^\dagger$         & 36.8 & 27.3 & 35.9 & 1.35 \\
Mistral-Small                 & 38.9 &  9.4 & 51.7 & 4.14 \\
Qwen3.5-2B                    & 37.8 &  8.5 & 53.7 & 4.45 \\
Qwen2.5-VL-3B                 & 21.6 & 65.2 & 13.2 & 0.33 \\
Qwen3-VL-2B                   & 40.5 &  9.7 & 49.7 & 4.18 \\
Gemma-3-4B$^\dagger$          &  6.0 & 88.0 &  6.0 & 0.07 \\
\bottomrule
\end{tabular}
\caption{Composition of field-level errors on name-matched
medications: each row gives the percentage of a model's total field
errors falling into each category, so the three columns sum to 100.
\emph{Wrong}: gold-present slot filled with a non-equivalent value
under the field-specific policy of \S\ref{sec:fieldscoring}.
\emph{Missing}: gold-present slot left null. \emph{Spurious}: gold-null
slot filled with an unsupported value. \emph{W/M}: wrong-to-missing
ratio. Correct decisions are excluded; accuracy is reported in
Appendix~\ref{app:fields}. Substitution-aligned medications are
excluded, so this measures field behavior conditional on successful
name identification. Qwen3-VL-235B abbreviates
Qwen3-VL-235B-A22B. $^\dagger$: output validity below 90\%.}
\label{tab:app-strategy}
\end{table}

\section{LLM-as-Judge Prompt}
\label{app:judge_prompt}

The frozen LLM judge (\S\ref{sec:fieldscoring}) scores equivalence
for the three free-text fields only (dosage instructions, frequency,
and special instructions); the medication name is never judge-scored
and requires exact match after canonicalization (\S\ref{subsec:matching_ident}).
The judging prompt (J0) is reproduced below with typographic
formatting; the exact plain-text prompt, the pair-presentation format,
and the response parser are released with the benchmark. Each request
presents candidate pairs under the anonymized-sorted condition
validated in Appendix~\ref{app:metric}, with the field name
supplied as context; the judge is the snapshot recorded in
Appendix~\ref{app:repro}, run at temperature~0.

\begin{figure}[tp]
\begin{promptbox}[breakable=false, fontupper=\small]{J0 --- LLM-as-judge prompt}
Decide whether text A and text B are semantically equivalent for the
specified prescription field.

Apply a strict clinical-equivalence rule. Mark equivalent only when
both texts preserve the same clinically relevant action, amount,
timing, condition, preparation, and other constraints expressed in
that field. Harmless wording differences, word order, and minor
transcription errors may be equivalent. A broader or narrower
instruction, or an added, removed, or changed clinical detail, is
not equivalent.

The pair is deliberately anonymous: do not assume either A or B is
the reference.

Return only the boolean equivalence decision for every pair\_id and
copy each pair\_id exactly. Do not provide a reason or explanation.
\end{promptbox}
\end{figure}

\section{Extraction Prompts}
\label{app:prompt}
The primary extraction prompt (P0) used in all main experiments is reproduced below with typographic formatting; the exact plain-text prompts are released with the benchmark. The four surface-form variants (P1--P4) used in the prompt-sensitivity ablation (Appendix~\ref{app:prompt-sens}) encode the identical schema and rules. In all conditions the JSON schema was appended verbatim to the prompt; no structured-output enforcement was used, so reported validity measures each model's unassisted schema compliance under identical instructions.

\begin{figure}[tp]
\begin{promptbox}[breakable=false, fontupper=\footnotesize]{P0 --- Primary Extraction Prompt}
\small
Read this prescription image and extract every prescribed medication. Return one medication object for each actual medication. Do not duplicate the same medication.

Field definitions:

\textbf{medication\_name}: only the medication or brand name. Do not include strength, dosage form, quantity, or instructions. Preserve the visible brand name and do not replace it with a generic drug. If written only in Arabic script, transliterate the name into Latin characters without translating it to a different drug.

\textbf{dose\_value}: numeric value of the medication strength or concentration only, such as \texttt{"500"} or \texttt{"100"}. Do not include the unit or the number of tablets, spoonfuls, or doses here.

\textbf{dose\_unit}: unit of the medication strength or concentration only, such as \texttt{"mg"} or \texttt{"mg/5 ml"}. Do not include the numeric value or the number of tablets, spoonfuls, or doses here.

\textbf{dosage\_instructions}: amount or action per administration, such as \texttt{"take 1 tablet"}, \texttt{"5 ml"}, or \texttt{"apply a thin layer"}. Do not include frequency, duration, or meal/bedtime timing here.

\textbf{route\_of\_administration}: route only, such as oral, topical, IV, IM, nasal, ophthalmic, or inhalation.

\textbf{dosage\_form}: physical form only, such as tablet, capsule, syrup, cream, drops, spray, vial, or ampoule.

\textbf{frequency}: how often the medication is used, such as once daily, every 8 hours, or as needed.

\textbf{duration}: total treatment duration only, such as for 3 days.

\textbf{special\_instructions}: additional timing, preparation, or conditional instructions not represented above, such as before meals, after lunch, before sleep, or mix with yogurt.

Translate non-name instruction text into concise English. Do not translate a brand name into a generic medication name. Place each piece of information in only one appropriate field. Do not repeat frequency, duration, dose, or dosage instructions in special\_instructions. Use \texttt{null} when information is absent, unreadable, uncertain, or cannot be assigned confidently. Do not infer information that is not visible. Return only data matching the JSON schema.
\end{promptbox}
\end{figure}

\section{Prompt Sensitivity}
\label{app:prompt-sens}
Table~\ref{tab:app-promptsens} reports identification metrics for four independently authored surface-form variants of P0 on a random 400-prescription subset, for three models spanning the leaderboard. The ordering is identical under all prompts (Kendall's $W$=1.0) and survives adversarial pairing: each model's worst prompt outperforms the next model's best.

\begin{table}[h]
\centering\small
\setlength{\tabcolsep}{4pt}
\begin{tabular}{llrrr}
\toprule
Model & Prompt & P & R & F1 \\
\midrule
\multirow{4}{*}{Claude-Sonnet-5} & P1 & 36.9 & 37.1 & 37.0 \\
 & P2 & 35.5 & 36.0 & 35.7 \\
 & P3 & 35.5 & 35.8 & 35.7 \\
 & P4 & 34.5 & 35.1 & 34.8 \\
\midrule
\multirow{4}{*}{Gemini-2.5-Flash-Lite} & P1 & 28.1 & 28.7 & 28.4 \\
 & P2 & 29.3 & 29.5 & 29.4 \\
 & P3 & 28.9 & 29.6 & 29.2 \\
 & P4 & 27.7 & 28.7 & 28.2 \\
\midrule
\multirow{4}{*}{Mistral-Small} & P1 & 14.4 & 12.9 & 13.6 \\
 & P2 & 15.0 & 13.6 & 14.3 \\
 & P3 & 14.4 & 12.8 & 13.5 \\
 & P4 & 13.5 & 12.1 & 12.8 \\
\bottomrule
\end{tabular}
\caption{Prompt-sensitivity ablation: identification precision, recall, and F1 (\%, answered basis; validity was uniformly high, so answered and all-cases coincide) on a random 400-prescription subset. P1: imperative prose; P2: reordered, rules-first prose; P3: field/definition table; P4: compact list.}
\label{tab:app-promptsens}
\end{table}

The four variants are shown below in the same typographic style as P0; each encodes the identical eight-field schema and rules (preserve the visible brand name, one fact per field, \texttt{null} for absent or unreadable values, no inference from medical knowledge) and differs only in wording and layout.

\begin{figure*}[t]
\begin{minipage}[t]{0.492\textwidth}
\vspace{0pt}%
\begin{promptbox}[breakable=false, fontupper=\footnotesize, equal height group=pgA]{P1 --- Imperative Prose Variant}
\small
Examine the prescription image and identify all medications that were actually prescribed. Create exactly one medication record for each distinct medication. Do not create duplicate records. For every medication, complete the following fields:
\textbf{medication\_name}: Copy only the visible medication or brand name. Exclude strength, dosage form, quantity, and usage instructions. Keep the visible brand name and do not replace it with a generic medication.
\textbf{dose\_value}: Record only the numeric value of the visible strength or concentration, for example \texttt{"500"} or \texttt{"100"}.
\textbf{dose\_unit}: Record only the visible unit associated with the strength or concentration, for example \texttt{"mg"} or \texttt{"mg/5 ml"}.
\textbf{dosage\_instructions}: Record the amount or action for one administration, such as \texttt{"take 1 tablet"}, \texttt{"5 ml"}, or \texttt{"apply a thin layer"}. Do not include frequency, duration, or meal or bedtime timing.
\textbf{route\_of\_administration}: Record only the route, such as oral, topical, IV, IM, nasal, ophthalmic, or inhalation.
\textbf{dosage\_form}: Record only the physical form, such as tablet, capsule, syrup, cream, drops, spray, vial, or ampoule.
\textbf{frequency}: Record how often the medication should be used, such as once daily, every 8 hours, or as needed.
\textbf{duration}: Record only the total treatment period, such as for 3 days.
\textbf{special\_instructions}: Record additional timing, preparation, or conditional instructions not represented by another field, such as before meals, after lunch, before sleep, or mix with yogurt.
Write non-name instructional text in concise English. Never translate a visible brand name into a generic medication. Do not repeat the same information in multiple fields. Use \texttt{null} whenever the information is absent, unreadable, uncertain, or cannot be assigned confidently. Do not infer information that is not visible in the image. Return only output conforming to the supplied JSON schema.
\end{promptbox}
\end{minipage}\hfill
\begin{minipage}[t]{0.492\textwidth}
\vspace{0pt}%
\begin{promptbox}[breakable=false, fontupper=\footnotesize, equal height group=pgA]{P2 --- Reordered, Rules-First Variant}
\small
Extract all prescribed medications from the image using the supplied JSON schema. Do not guess. Use \texttt{null} for any information that is absent, unreadable, uncertain, or not clearly assignable. Do not use medical knowledge to infer information that is not visible. Return one object for each distinct actual medication and do not create duplicates. Preserve the visible brand name and never substitute a generic drug. Translate only non-name instructional text into concise English. For each medication, separate the visible information as follows:
\textbf{medication\_name}: medication or brand name only; exclude strength, form, quantity, and instructions.
\textbf{dose\_value}: numeric value of the strength or concentration only, such as \texttt{"500"} or \texttt{"100"}; exclude the unit and the amount administered.
\textbf{dose\_unit}: unit of the strength or concentration only, such as \texttt{"mg"} or \texttt{"mg/5 ml"}; exclude the numeric value and the amount administered.
\textbf{dosage\_instructions}: amount or action per administration, such as \texttt{"take 1 tablet"}, \texttt{"5 ml"}, or \texttt{"apply a thin layer"}; exclude frequency, duration, and timing.
\textbf{route\_of\_administration}: route only, such as oral, topical, IV, IM, nasal, ophthalmic, or inhalation.
\textbf{dosage\_form}: physical form only, such as tablet, capsule, syrup, cream, drops, spray, vial, or ampoule.
\textbf{frequency}: how often the medication is used, such as once daily, every 8 hours, or as needed.
\textbf{duration}: total treatment period only, such as for 3 days.
\textbf{special\_instructions}: additional timing, preparation, or conditional information, such as before meals, after lunch, before sleep, or mix with yogurt.
Place each visible fact in only one appropriate field. Do not repeat dose, frequency, duration, or administration information in special\_instructions. Return only data conforming to the supplied JSON schema.
\end{promptbox}
\end{minipage}
\end{figure*}

\begin{figure*}[t]
\begin{minipage}[t]{0.492\textwidth}
\vspace{0pt}%
\begin{promptbox}[breakable=false, fontupper=\footnotesize, equal height group=pgB]{P3 --- Field/Definition Table Variant}
\small
Task: Convert the prescription image into the supplied medication JSON schema. Create one record for each distinct medication. Do not duplicate medications.

\begin{tabular}{@{}p{2.4cm}p{4.3cm}@{}}
\textbf{Field} & \textbf{Required content} \\
medication\_name & Visible medication or brand name only. Exclude strength, form, quantity, and instructions. Preserve the brand and do not substitute a generic. \\
dose\_value & Numeric value of the strength or concentration only, for example \texttt{"500"} or \texttt{"100"}. Exclude the unit and the amount taken. \\
dose\_unit & Unit of the strength or concentration only, for example \texttt{"mg"} or \texttt{"mg/5 ml"}. Exclude the numeric value and the amount taken. \\
dosage\_instructions & Amount or action per administration, for example \texttt{"take 1 tablet"}, \texttt{"5 ml"}, or \texttt{"apply a thin layer"}. Exclude frequency, duration, and timing. \\
route\_of\_ administration & Route only: oral, topical, IV, IM, nasal, ophthalmic, inhalation, or another visible route. \\
dosage\_form & Physical form only: tablet, capsule, syrup, cream, drops, spray, vial, ampoule, or another visible form. \\
frequency & How often the medication is used, such as once daily, every 8 hours, or as needed. \\
duration & Total treatment duration only, such as for 3 days. \\
special\_instructions & Additional timing, preparation, or conditional instructions, such as before meals, after lunch, before sleep, or mix with yogurt. \\
\end{tabular}

Global rules: Translate non-name instructional text into concise English. Do not translate a brand name into a generic drug. Put each fact in one field only. Use \texttt{null} when information is absent, unreadable, or uncertain. Do not infer information not visible in the image. Return only data conforming to the supplied JSON schema.
\end{promptbox}
\end{minipage}\hfill
\begin{minipage}[t]{0.492\textwidth}
\vspace{0pt}%
\begin{promptbox}[breakable=false, fontupper=\footnotesize, equal height group=pgB]{P4 --- Compact List Variant}
\small
Read the prescription and return every distinct prescribed medication using the supplied JSON schema. For each medication:
\textbf{medication\_name}: visible brand or medication name only; no strength, form, quantity, or instructions; never replace a brand with a generic.
\textbf{dose\_value}: numeric value of the visible strength or concentration only, such as \texttt{"500"} or \texttt{"100"}.
\textbf{dose\_unit}: unit of the visible strength or concentration only, such as \texttt{"mg"} or \texttt{"mg/5 ml"}.
\textbf{dosage\_instructions}: amount or action per use, such as \texttt{"take 1 tablet"}, \texttt{"5 ml"}, or \texttt{"apply a thin layer"}.
\textbf{route\_of\_administration}: route only, such as oral, topical, IV, IM, nasal, ophthalmic, or inhalation.
\textbf{dosage\_form}: form only, such as tablet, capsule, syrup, cream, drops, spray, vial, or ampoule.
\textbf{frequency}: how often it is used, such as once daily, every 8 hours, or as needed.
\textbf{duration}: total treatment duration only, such as for 3 days.
\textbf{special\_instructions}: other timing, preparation, or conditional directions, such as before meals, after lunch, before sleep, or mix with yogurt.
Translate non-name instructions into concise English. Do not duplicate medications or information across fields. Use \texttt{null} when something is absent, unreadable, or uncertain, and never infer information not visible in the image. Return only schema-conforming data.
\end{promptbox}
\end{minipage}
\end{figure*}

\section{Full Field-Recall Tables}
\label{app:fields}
Tables~\ref{tab:app-5a} and~\ref{tab:app-5b} give per-field recall for
all 20 models. Recall is computed over gold-present occurrences of
each field; the two tables differ only in which medications enter the
denominator. Table~\ref{tab:app-5a} uses the deployment denominator,
counting every gold occurrence including those in medications the
model never found. Table~\ref{tab:app-5b} conditions on the
medication being aligned, removing the ``drug never found'' effect
and isolating field recovery.

Comparing a field across the pair localizes its failure: where
Table~\ref{tab:app-5b} is far above Table~\ref{tab:app-5a}, the
failure is upstream: the field is recoverable, but the medication
carrying it was not found. Where Table~\ref{tab:app-5b} remains low,
the field itself is not recovered even when the drug is located. The
structural gradient of \S\ref{sec:fields} (closed-vocabulary fields
far above free-text fields) holds in both tables for every model.

The two orderings also diverge. Qwen3-VL-32B ranks second by mean
conditional field recall (40.0) while ranking eleventh by
identification F1, and Mistral-Small ranks fourth by mean with an F1
of 9.7. Field recovery conditional on alignment is therefore close to
independent of identification skill: models that rarely find the
medication may still recover its structured fields once they do,
which is the same detection-before-transcription ordering of
\S\ref{sec:decomp} seen from the field side.

\begin{table*}[t]
\centering\footnotesize
\setlength{\tabcolsep}{3.0pt}
\begin{tabular}{lrrrrrrrrr}
\toprule
Model & DVal & DUnit & Instr. & Route & Form & Freq. & Dur. & Special & Mean \\
\midrule
Grok-4.5
& 42.7 & 31.5 & 5.3 & 70.3 & 50.0 & 31.3 & 21.2 & 9.2 & 32.7 \\
Claude-Sonnet-5
& 49.8 & 34.6 & 5.5 & 70.1 & 53.1 & 16.2 & 15.6 & 4.4 & 31.2 \\
Gemini-3.1-Pro$^\dagger$
& 35.5 & 26.5 & 2.1 & 52.0 & 44.6 & 34.9 & 32.3 & 15.8 & 30.5 \\
Qwen3-VL-32B$^\dagger$
& 37.6 & 27.0 & 13.1 & 57.8 & 45.6 & 27.8 & 13.7 & 3.1 & 28.2 \\
Qwen2.5-VL-72B
& 38.2 & 26.8 & 10.3 & 63.1 & 48.2 & 20.3 & 11.5 & 1.8 & 27.5 \\
Qwen3-VL-235B-A22B$^\dagger$
& 35.5 & 26.3 & 10.1 & 47.1 & 38.9 & 21.0 & 7.7 & 2.3 & 23.6 \\
GPT-5.6-Luna
& 40.9 & 27.5 & 3.3 & 38.1 & 35.7 & 11.4 & 9.6 & 6.0 & 21.6 \\
Mistral-Small
& 22.7 & 15.5 & 8.6 & 51.1 & 38.1 & 25.3 & 7.7 & 1.4 & 21.3 \\
Qwen3.5-2B
& 22.8 & 16.2 & 8.0 & 50.3 & 37.9 & 24.6 & 8.0 & 0.2 & 21.0 \\
Qwen3-VL-2B
& 23.0 & 15.8 & 8.1 & 50.0 & 37.3 & 23.0 & 3.9 & 0.3 & 20.2 \\
Gemini-2.5-Flash-Lite
& 29.9 & 20.5 & 2.2 & 31.2 & 30.1 & 17.0 & 13.7 & 5.2 & 18.7 \\
Gemma-3-27B
& 26.9 & 20.1 & 0.8 & 35.0 & 34.7 & 11.4 & 5.1 & 1.8 & 17.0 \\
MiniMax-M3
& 26.6 & 19.4 & 2.9 & 35.5 & 31.0 & 10.6 & 6.0 & 3.4 & 16.9 \\
Qwen3-VL-4B$^\dagger$
& 24.9 & 16.7 & 3.1 & 36.5 & 29.8 & 10.2 & 2.8 & 0.1 & 15.5 \\
Qwen2.5-VL-7B$^\dagger$
& 20.5 & 14.7 & 1.0 & 40.6 & 31.6 & 6.8 & 4.0 & 0.6 & 15.0 \\
Llama-4-Maverick
& 25.9 & 18.1 & 2.0 & 16.1 & 23.7 & 10.1 & 7.1 & 1.5 & 13.1 \\
Claude-Haiku-4.5$^\dagger$
& 20.7 & 15.3 & 0.4 & 28.9 & 17.0 & 1.8 & 0.7 & 0.2 & 10.6 \\
Qwen2.5-VL-3B
& 11.1 & 7.3 & 0.7 & 38.0 & 17.4 & 2.9 & 0.0 & 0.0 & 9.7 \\
Gemma-3-12B
& 19.5 & 13.5 & 0.2 & 4.4 & 20.8 & 1.5 & 2.0 & 0.0 & 7.7 \\
Gemma-3-4B$^\dagger$
& 13.3 & 9.5 & 0.1 & 1.2 & 8.4 & 0.1 & 0.0 & 0.0 & 4.1 \\
\bottomrule
\end{tabular}
\caption{Field recall (\%), using the deployment denominator:
all gold-present occurrences of each field, including occurrences
belonging to omitted medications. DVal and DUnit denote dose
value and dose unit, respectively. Mean is the unweighted
macro-average across the eight clinical fields. Sorted by mean.
$^\dagger$Output validity below 90\%.}
\label{tab:app-5a}
\end{table*}

\begin{table*}[t]
\centering\footnotesize
\setlength{\tabcolsep}{3.0pt}
\begin{tabular}{lrrrrrrrrr}
\toprule
Model & DVal & DUnit & Instr. & Route & Form & Freq. & Dur. & Special & Mean \\
\midrule
Gemini-3.1-Pro$^\dagger$
& 57.5 & 42.9 & 3.3 & 81.0 & 70.2 & 55.0 & 49.9 & 25.4 & 48.2 \\
Qwen3-VL-32B$^\dagger$
& 52.6 & 37.8 & 18.5 & 83.6 & 65.2 & 39.8 & 18.8 & 3.9 & 40.0 \\
Grok-4.5
& 48.6 & 35.9 & 6.0 & 81.2 & 57.5 & 36.3 & 24.5 & 10.2 & 37.5 \\
Mistral-Small
& 38.7 & 26.3 & 14.2 & 84.9 & 63.6 & 42.7 & 13.2 & 2.1 & 35.7 \\
Claude-Sonnet-5
& 56.6 & 39.3 & 6.3 & 80.7 & 60.9 & 18.5 & 17.6 & 4.8 & 35.6 \\
Qwen2.5-VL-72B
& 46.6 & 32.6 & 12.5 & 76.9 & 58.9 & 24.7 & 13.9 & 2.1 & 33.5 \\
Qwen3.5-2B
& 36.0 & 25.6 & 12.5 & 80.1 & 60.4 & 39.1 & 13.2 & 0.2 & 33.4 \\
Qwen3-VL-2B
& 37.9 & 26.1 & 12.9 & 81.2 & 60.9 & 37.3 & 6.6 & 0.5 & 32.9 \\
Qwen3-VL-235B-A22B$^\dagger$
& 48.2 & 35.6 & 13.7 & 65.3 & 53.3 & 28.7 & 10.0 & 2.8 & 32.2 \\
GPT-5.6-Luna
& 58.2 & 39.1 & 4.6 & 53.3 & 49.5 & 15.8 & 12.8 & 7.8 & 30.1 \\
Qwen3-VL-4B$^\dagger$
& 45.6 & 30.6 & 5.8 & 69.9 & 56.4 & 19.1 & 5.1 & 0.1 & 29.1 \\
Qwen2.5-VL-7B$^\dagger$
& 35.3 & 25.5 & 1.7 & 72.0 & 55.9 & 11.8 & 6.9 & 1.0 & 26.3 \\
MiniMax-M3
& 38.2 & 27.8 & 4.2 & 52.0 & 45.4 & 15.5 & 8.9 & 4.6 & 24.6 \\
Gemini-2.5-Flash-Lite
& 34.5 & 23.7 & 2.6 & 36.8 & 35.5 & 20.0 & 16.1 & 5.8 & 21.9 \\
Gemma-3-27B
& 34.5 & 25.9 & 1.1 & 45.3 & 44.8 & 14.7 & 6.5 & 2.2 & 21.9 \\
Claude-Haiku-4.5$^\dagger$
& 35.3 & 26.1 & 0.7 & 51.9 & 30.2 & 3.2 & 1.1 & 0.3 & 18.6 \\
Qwen2.5-VL-3B
& 20.7 & 13.7 & 1.3 & 71.0 & 32.1 & 5.3 & 0.0 & 0.0 & 18.0 \\
Llama-4-Maverick
& 35.5 & 24.9 & 2.8 & 22.4 & 32.8 & 13.9 & 9.5 & 2.0 & 18.0 \\
Gemma-3-12B
& 27.7 & 19.1 & 0.3 & 6.3 & 29.6 & 2.1 & 2.8 & 0.0 & 11.0 \\
Gemma-3-4B$^\dagger$
& 21.4 & 15.2 & 0.2 & 1.9 & 13.5 & 0.1 & 0.0 & 0.0 & 6.5 \\
\bottomrule
\end{tabular}
\caption{Field recall (\%), conditional on the medication
being aligned. DVal and DUnit denote dose value and dose
unit, respectively. Mean is the unweighted macro-average
across the eight clinical fields. Sorted by mean. Dosage
instructions and special instructions remain near zero for most
models even when the medication is found; see also the
misplacement audit (Appendix~\ref{app:misplacement}).
$^\dagger$Output validity below 90\%.}
\label{tab:app-5b}
\end{table*}

\section{Dispensing-Critical Accuracy}
\label{app:core}

Table~\ref{tab:core} complements the complete-medication endpoint
of Table~\ref{tab:main} (\S\ref{sec:overall}): all 20 models are
scored on the 1{,}657 medications (24.9\% of the 6{,}651 gold
medications) in which all four dispensing-critical fields (dose
value, dose unit, route of administration, and dosage form) are
populated in gold. A medication counts as correct only if the exact
canonicalized name and all four core fields are correct under the
field-specific policy of \S\ref{sec:fieldscoring}. Because no
gold-null field occurs in this subset, correctly-blank credit is
impossible; medications belonging to missing or invalid outputs
score zero. The three strongest models reach 21.0\%, 16.8\%, and
15.9\%, so the near-zero complete-order numbers of
Table~\ref{tab:main} are not an artifact of the sparsely populated
duration and special-instruction fields.

\begin{table}[t]
\centering\small
\setlength{\tabcolsep}{6pt}
\begin{tabular}{lc}
\toprule
Model & Core accuracy (\%) \\
\midrule
\multicolumn{2}{l}{\textit{Closed-source}} \\
Claude-Sonnet-5            & 21.0 \\
Grok-4.5                   & 16.8 \\
Gemini-3.1-Pro$^\dagger$   & 15.9 \\
GPT-5.6-Luna               & 12.0 \\
Gemini-2.5-Flash-Lite      & 5.3 \\
Claude-Haiku-4.5$^\dagger$ & 3.7 \\
\midrule
\multicolumn{2}{l}{\textit{Open-weight}} \\
Qwen2.5-VL-72B               & 11.8 \\
Qwen3-VL-235B-A22B$^\dagger$ & 10.0 \\
Qwen3-VL-32B$^\dagger$       & 9.5 \\
MiniMax-M3                   & 8.2 \\
Mistral-Small                & 7.4 \\
Gemma-3-27B                  & 4.7 \\
Qwen3-VL-4B$^\dagger$        & 4.6 \\
Qwen2.5-VL-7B$^\dagger$      & 3.9 \\
Qwen3-VL-2B                  & 3.6 \\
Llama-4-Maverick             & 3.4 \\
Qwen3.5-2B                   & 3.0 \\
Qwen2.5-VL-3B                & 1.6 \\
Gemma-3-12B                  & 0.6 \\
Gemma-3-4B$^\dagger$         & 0.0 \\
\bottomrule
\end{tabular}
\caption{Dispensing-critical accuracy for all 20 models: exact
medication name plus correct dose value, dose unit, route, and
dosage form, on the 1{,}657 medications with all four populated in
gold. No correctly-blank credit is possible; missing or invalid
output scores zero. $^\dagger$: output validity below 90\%
(Table~\ref{tab:main}). All values \%.}
\label{tab:core}
\end{table}

\section{Field-Misplacement Audit}
\label{app:misplacement}
A possible benign explanation for near-zero free-text field recall (\S\ref{sec:fields}) is that models extract the content but place it in the wrong field. We audit this directly. For every exactly name-matched medication (the pipeline's TP set; identity certain), an ordered event $A\!\rightarrow\!B$ is counted when a value emitted in predicted field $B$ matches a non-null gold value of a \emph{different} field $A$, while field $A$ itself is not already correct. Values are compared after Unicode normalization, lowercasing, Arabic-diacritic and punctuation removal, whitespace normalization, and normalization of numerals and common unit variants; a match requires canonicalized exact equality or, for multi-token free-text values, chrF $\geq 0.90$. Null values, within-field matches, and single tokens shorter than three characters are excluded, and each ordered pathway is counted once per medication. The detector is deliberately strict: it captures verbatim-level displacement, so the audit measures \emph{detectable} misplacement.

\begin{table*}[t]
\centering\footnotesize
\setlength{\tabcolsep}{4pt}
\begin{tabular}{lrrrrr}
\toprule
Model & Name-matched $n$ & Events & Affected & /1{,}000 & Free-text-sourced \\
\midrule
Gemini-2.5-Flash-Lite & 1{,}509 & 50 & 41 & 33.1 & 19 \\
Claude-Sonnet-5 & 1{,}983 & 10 & 10 & 5.0 & 2 \\
Gemini-3.1-Pro & 2{,}096 & 15 & 12 & 7.2 & 3 \\
Qwen3-VL-235B-A22B & 1{,}156 & 9 & 9 & 7.8 & 1 \\
Grok-4.5 & 1{,}947 & 9 & 8 & 4.6 & 3 \\
MiniMax-M3 & 1{,}279 & 16 & 13 & 12.5 & 4 \\
GPT-5.6-Luna & 1{,}505 & 7 & 7 & 4.7 & 0 \\
Claude-Haiku-4.5 & 704 & 17 & 11 & 24.2 & 0 \\
Mistral-Small & 629 & 5 & 5 & 8.0 & 0 \\
Llama-4-Maverick & 1{,}249 & 28 & 25 & 22.4 & 5 \\
Qwen3-VL-32B & 899 & 11 & 10 & 12.2 & 1 \\
Gemma-3-12B & 774 & 9 & 9 & 11.6 & 0 \\
Gemma-3-27B & 1{,}091 & 15 & 15 & 13.8 & 1 \\
Qwen2.5-VL-72B & 1{,}224 & 22 & 19 & 18.0 & 8 \\
Qwen2.5-VL-3B & 572 & 2 & 2 & 3.5 & 0 \\
Qwen2.5-VL-7B & 699 & 21 & 16 & 30.0 & 9 \\
Gemma-3-4B & 564 & 1 & 1 & 1.8 & 0 \\
Qwen3-VL-2B & 525 & 19 & 16 & 36.2 & 14 \\
Qwen3-VL-4B$^\dagger$ & 588 & 15 & 12 & 25.5 & 6 \\
Qwen3.5-2B & 577 & 6 & 6 & 10.4 & 1 \\
\bottomrule
\end{tabular}
\caption{Field-misplacement audit over exactly name-matched (TP) medications. \emph{Affected}: distinct medications with at least one event. \emph{Free-text-sourced}: events whose source field is dosage instructions or special instructions, i.e., free-text content found displaced into another field---the only events that could rescue free-text recall. Substitution-aligned medications are not audited, since field comparison presupposes certain medication identity. $^\dagger$61.5\% output validity; its TP base is correspondingly small. Per-pathway distributions are released with the benchmark.}
\label{tab:app-misplacement}
\end{table*}

Misplacement is rare everywhere: 1--50 events per model, at most 36 per 1{,}000 name-matched medications. Decisive for \S\ref{sec:fields} is the free-text-sourced subset: displaced dosage- or special-instruction content occurs at most 12.6 times per 1{,}000 name-matched medications (Gemini-2.5-Flash-Lite; median across models $\approx$1 per 1{,}000), against conditional free-text recall failure rates above 90\%. Detectable misplacement therefore accounts for on the order of one percent of free-text field failure. The most common pathways are instead small confusions among adjacent slots (dose value or dosage form leaking into dosage instructions; frequency and special instructions exchanged), consistent with occasional schema-boundary noise rather than systematic repackaging.

\section{Insertion Profile, Substitution Grading, and Joint Error Summary}
\label{app:insertions}
 
\begin{figure}[t]
\centering
\includegraphics[width=\columnwidth]{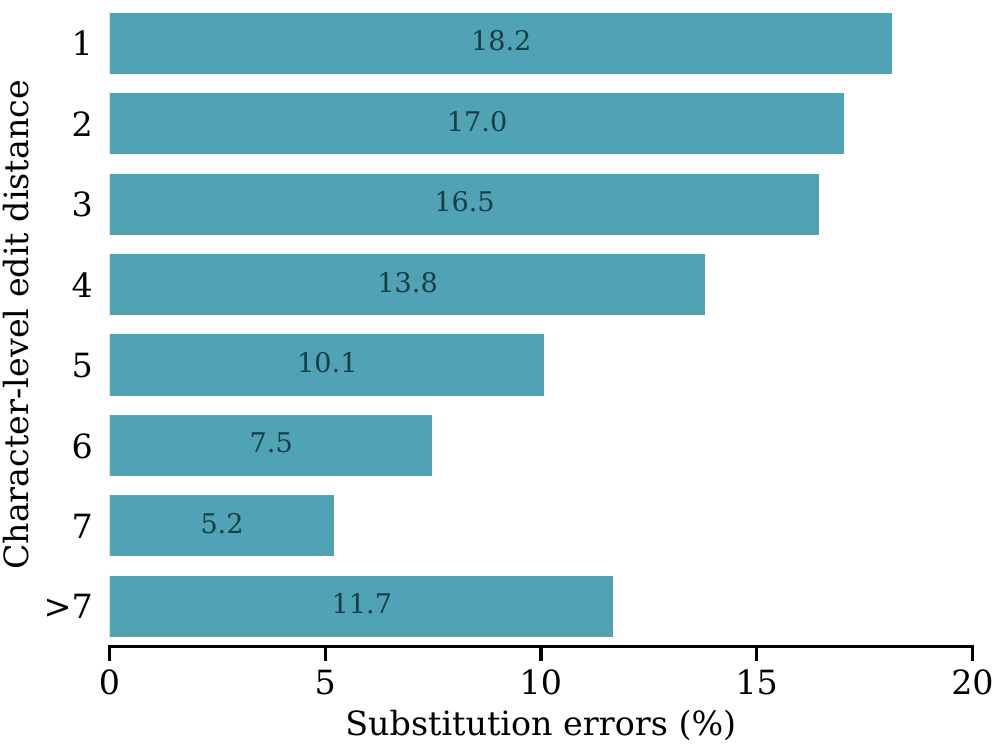}
\caption{Character-level Levenshtein edit-distance distribution over
substitution-aligned medication-name errors, pooled across all 20 models
and computed on canonicalized names (\S\ref{subsec:matching_ident}). Each bar is
the percentage of substitutions at that distance. Over a third of
substitutions lie within two edits of the gold name: model misnames are
predominantly near-miss reads in the orthographic neighborhood where
LASA confusions occur, not unrelated strings.}
\label{fig:sub-edit-dist}
\end{figure}

Table~\ref{tab:app-insertions} profiles the insertions (emitted medications with no gold counterpart) of every model, Table~\ref{tab:app-substitutions} grades the substitutions (aligned but misnamed medications) against the drug registry, and Table~\ref{tab:commission-omission} summarizes the two error directions jointly.
 
Most insertion names are either registry-unresolvable strings or probable misspellings of real drugs. Following \S\ref{sec:danger}, we do not label registry-unresolved strings ``fabricated'': registry coverage gaps cannot be excluded without manual audit.

The share of insertions that resolve to real registry drugs with no gold slot is highest for the two strongest identifiers, Gemini-3.1-Pro (33.2\%) and Grok-4.5 (26.6\%), plausibly annotation gaps rather than model error, and an audit signal we use for ongoing gold refinement.
 
Substitution grading is reported as counts with intervals, not as a danger ranking: only 0.8--7.8\% of substitutions have both names registry-resolvable, so per-model percentages rest on 30--250 graded events and their Wilson intervals overlap for nearly all models.

Figure \ref{fig:sub-edit-dist} gives the character-level Levenshtein distance between predicted and gold names over all substitution-aligned pairs, computed on canonicalized names (\S\ref{subsec:matching_ident}) and pooled across all 20 models. The distribution is concentrated at small distances: 18.2\% of substitutions are a single edit from the gold name, 35.2\% lie within two edits, and 65.5\% within four. Substitutions are therefore predominantly near-miss reads of the correct name rather than unrelated strings: the orthographic neighborhood in which LASA confusions arise, with a long tail (11.7\% beyond seven edits) of wholesale misreads. Because the distribution pools models, it is weighted toward the substitution-heavy stronger models (\S\ref{sec:decomp}).

Table~\ref{tab:commission-omission} combines the two directions. The commission rate counts automatically flagged commission errors: confirmed different-class substitutions (Table~\ref{tab:app-substitutions}) plus registry-unresolved insertions (Table~\ref{tab:app-insertions}) per 100 emitted medications; the omission burden is the share of gold medications never produced, i.e., the omission share of Figure~\ref{fig:decomp}. No model is strong on both axes, and low commission can be bought by emitting less (e.g., Gemini-3.1-Pro), so neither column alone supports a safety reading.
 
\begin{table*}[t]
\centering\footnotesize
\setlength{\tabcolsep}{4pt}
\begin{tabular}{lrrrrr}
\toprule
Model & Insertions & Per 100 emitted & Unresolved str.\ \% & Prob.\ misspelling \% & Resolvable unmatched \% \\
\midrule
Gemini-3.1-Pro & 587 & 12.2 & 21.0 & 45.8 & 33.2 \\
Claude-Sonnet-5 & 967 & 14.5 & 41.7 & 46.2 & 12.1 \\
Qwen3-VL-235B-A22B & 869 & 15.6 & 29.9 & 57.4 & 12.7 \\
Qwen3-VL-32B & 850 & 16.0 & 29.5 & 61.2 & 9.3 \\
Grok-4.5 & 1{,}236 & 18.0 & 29.4 & 44.0 & 26.6 \\
Qwen2.5-VL-72B & 1{,}319 & 19.9 & 27.8 & 59.1 & 13.1 \\
Qwen2.5-VL-7B & 921 & 20.0 & 45.5 & 49.4 & 5.1 \\
Gemini-2.5-Flash-Lite & 1{,}391 & 20.0 & 49.7 & 42.6 & 7.8 \\
Qwen3-VL-2B & 1{,}115 & 22.1 & 40.6 & 50.2 & 9.2 \\
Qwen3.5-2B & 1{,}196 & 22.9 & 33.3 & 56.8 & 10.0 \\
Qwen3-VL-4B$^\dagger$ & 1{,}042 & 23.5 & 35.7 & 53.6 & 10.8 \\
GPT-5.6-Luna & 1{,}494 & 24.3 & 45.6 & 39.2 & 15.3 \\
Gemma-3-27B & 1{,}891 & 27.3 & 37.1 & 54.9 & 8.0 \\
Llama-4-Maverick & 1{,}951 & 29.3 & 29.7 & 50.3 & 20.0 \\
MiniMax-M3 & 1{,}900 & 30.1 & 23.7 & 51.2 & 25.1 \\
Qwen2.5-VL-3B & 1{,}718 & 33.1 & 46.2 & 45.5 & 8.3 \\
Claude-Haiku-4.5 & 1{,}886 & 34.2 & 36.3 & 51.1 & 12.7 \\
Gemma-3-12B & 2{,}681 & 37.0 & 43.4 & 51.3 & 5.3 \\
Gemma-3-4B & 2{,}474 & 37.7 & 50.7 & 46.5 & 2.8 \\
Mistral-Small & 2{,}491 & 39.8 & 19.4 & 56.3 & 24.3 \\
\bottomrule
\end{tabular}

\caption{Insertion profile, sorted by insertions per 100 emitted medications. \emph{Unresolved str.}: name not in the drug registry and not close to any entry (a registry-coverage or string-resolution failure, not a confirmed fabrication). \emph{Prob.\ misspelling}: nearest registry entry very close (a real drug, misread). \emph{Resolvable unmatched}: a real registry drug with no gold slot (possible over-prediction or gold-annotation gap; highest for Gemini-3.1-Pro and Grok-4.5). $^\dagger$61.5\% output validity.}
\label{tab:app-insertions}
\end{table*}
 
\begin{table*}[t]
\centering\footnotesize
\setlength{\tabcolsep}{5pt}
\begin{tabular}{lrrrrrr}
\toprule
Model & \makecell[r]{Gradable $n/N$\\(cov.\ \%)} & \makecell[r]{Same\\ingr.\ \%} & \makecell[r]{Comp.\\mism.\ \%} & \makecell[r]{Same-\\class \%} & \makecell[r]{Diff.-\\class \%} & \makecell[r]{Diff.-\\class $n$} \\
\midrule
Grok-4.5 & 250/3677 (6.8) & 32.8 & 10.8 & 6.8 & 49.6\,{\scriptsize$\pm$6.2} & 124 \\
Mistral-Small & 245/3139 (7.8) & 15.1 & 7.4 & 8.2 & 69.4\,{\scriptsize$\pm$5.7} & 170 \\
MiniMax-M3 & 195/3140 (6.2) & 30.3 & 15.4 & 6.2 & 48.2\,{\scriptsize$\pm$7.0} & 94 \\
Gemini-3.1-Pro & 155/2146 (7.2) & 40.7 & 14.8 & 12.3 & 32.3\,{\scriptsize$\pm$7.3} & 50 \\
GPT-5.6-Luna & 153/3146 (4.9) & 45.1 & 10.5 & 5.2 & 39.2\,{\scriptsize$\pm$7.7} & 60 \\
Qwen2.5-VL-72B & 153/4102 (3.7) & 35.3 & 9.2 & 3.9 & 51.6\,{\scriptsize$\pm$7.8} & 79 \\
Llama-4-Maverick & 146/3458 (4.2) & 37.0 & 15.1 & 4.8 & 43.2\,{\scriptsize$\pm$8.0} & 63 \\
Qwen3-VL-235B & 105/3550 (3.0) & 41.9 & 15.2 & 4.8 & 38.1\,{\scriptsize$\pm$9.1} & 40 \\
Claude-Sonnet-5 & 99/3729 (2.7) & 43.4 & 19.2 & 8.1 & 29.3\,{\scriptsize$\pm$8.9} & 29 \\
Qwen3.5-2B & 97/3447 (2.8) & 27.8 & 12.4 & 4.1 & 55.7\,{\scriptsize$\pm$9.7} & 54 \\
Gemma-3-27B & 96/3936 (2.4) & 40.6 & 24.0 & 4.2 & 31.2\,{\scriptsize$\pm$9.1} & 30 \\
Claude-Haiku-4.5 & 93/2926 (3.2) & 38.7 & 14.0 & 3.2 & 44.1\,{\scriptsize$\pm$9.9} & 41 \\
Qwen3-VL-32B & 93/3563 (2.6) & 38.7 & 7.5 & 9.7 & 44.1\,{\scriptsize$\pm$9.9} & 41 \\
Qwen3-VL-2B & 82/3417 (2.4) & 34.2 & 8.5 & 1.2 & 56.1\,{\scriptsize$\pm$10.5} & 46 \\
Qwen3-VL-4B$^\dagger$ & 74/2803 (2.6) & 37.8 & 12.2 & 6.8 & 43.2\,{\scriptsize$\pm$11.0} & 32 \\
Gemini-2.5-Flash-Lite & 69/4055 (1.7) & 50.7 & 20.3 & 5.8 & 23.2\,{\scriptsize$\pm$9.8} & 16 \\
Qwen2.5-VL-3B & 68/2894 (2.3) & 33.8 & 10.3 & 7.4 & 48.5\,{\scriptsize$\pm$11.6} & 33 \\
Gemma-3-12B & 61/3792 (1.6) & 47.5 & 19.7 & 1.6 & 31.1\,{\scriptsize$\pm$11.4} & 19 \\
Qwen2.5-VL-7B & 51/2991 (1.7) & 52.9 & 11.8 & 5.9 & 29.4\,{\scriptsize$\pm$12.2} & 15 \\
Gemma-3-4B & 30/3531 (0.8) & 30.0 & 23.3 & 16.7 & 30.0\,{\scriptsize$\pm$15.6} & 9 \\
\bottomrule
\end{tabular}
\caption{Substitution grading against the drug registry, sorted by gradable coverage. Category percentages are over the gradable subset: \emph{same ingredients} (different brand, same actives clinically benign), \emph{composition mismatch} (overlapping but unequal active sets), \emph{same-class} and \emph{different-class} wrong drug (disjoint actives; different class is the clearest hazard). $\pm$: half-width of the 95\% Wilson interval on the different-class percentage (the interval is asymmetric, so reconstructed bounds are approximate); \emph{diff.-class $n$} is the confirmed count, a lower bound over all substitutions. Intervals overlap for nearly all models only Mistral-Small separates as a high outlier so this table supports the existence of different-class errors across all models, not a per-model danger ranking. $^\dagger$61.5\% output validity.}
\label{tab:app-substitutions}
\end{table*}

\begin{table}[ht]
\centering
\small
\begin{tabular}{@{}lrr@{}}
\toprule
\textbf{Model} & \textbf{Comm.} & \textbf{Om.} \\
 & \textbf{/100 emitted} & \textbf{(\% gold)} \\
\midrule
Gemini-3.1-Pro$^\dagger$ & \cellcolor{babyblue!0}3.6 & \cellcolor{babyblue!44}36.2 \\
Qwen3-VL-235B-A22B$^\dagger$ & \cellcolor{babyblue!8}5.4 & \cellcolor{babyblue!30}29.2 \\
Qwen3-VL-32B$^\dagger$ & \cellcolor{babyblue!9}5.5 & \cellcolor{babyblue!38}32.9 \\
Claude-Sonnet-5 & \cellcolor{babyblue!13}6.5 & \cellcolor{babyblue!0}14.1 \\
Qwen2.5-VL-72B & \cellcolor{babyblue!14}6.7 & \cellcolor{babyblue!12}19.9 \\
Grok-4.5 & \cellcolor{babyblue!16}7.1 & \cellcolor{babyblue!3}15.4 \\
MiniMax-M3 & \cellcolor{babyblue!22}8.6 & \cellcolor{babyblue!39}33.6 \\
Qwen3.5-2B & \cellcolor{babyblue!23}8.7 & \cellcolor{babyblue!51}39.5 \\
Qwen3-VL-4B$^\dagger$ & \cellcolor{babyblue!25}9.1 & \cellcolor{babyblue!70}49.0 \\
Qwen2.5-VL-7B$^\dagger$ & \cellcolor{babyblue!26}9.4 & \cellcolor{babyblue!61}44.5 \\
Llama-4-Maverick & \cellcolor{babyblue!27}9.7 & \cellcolor{babyblue!30}29.2 \\
Qwen3-VL-2B & \cellcolor{babyblue!28}9.9 & \cellcolor{babyblue!53}40.7 \\
Gemini-2.5-Flash-Lite & \cellcolor{babyblue!30}10.2 & \cellcolor{babyblue!4}16.3 \\
Mistral-Small & \cellcolor{babyblue!31}10.4 & \cellcolor{babyblue!59}43.4 \\
Gemma-3-27B & \cellcolor{babyblue!31}10.6 & \cellcolor{babyblue!21}24.4 \\
GPT-5.6-Luna & \cellcolor{babyblue!38}12.1 & \cellcolor{babyblue!32}30.1 \\
Claude-Haiku-4.5$^\dagger$ & \cellcolor{babyblue!43}13.1 & \cellcolor{babyblue!63}45.4 \\
Qwen2.5-VL-3B & \cellcolor{babyblue!55}15.9 & \cellcolor{babyblue!68}47.9 \\
Gemma-3-12B & \cellcolor{babyblue!57}16.3 & \cellcolor{babyblue!35}31.4 \\
Gemma-3-4B$^\dagger$ & \cellcolor{babyblue!70}19.2 & \cellcolor{babyblue!49}38.4 \\
\bottomrule
\end{tabular}
\caption{Joint error summary: automatically flagged commission errors (different-class substitutions of Table~\ref{tab:app-substitutions} + registry-unresolved insertions of Table~\ref{tab:app-insertions}, per 100 emitted) and omission burden (\% of gold never produced; the omission share of Figure~\ref{fig:decomp}), sorted by commission rate. Cell shading is min--max normalized per column; here \emph{darker = worse} (both metrics are error rates). $^\dagger$: output validity below 90\%, so the omission column is inflated by non-response rather than genuine skipping.}
\label{tab:commission-omission}
\end{table}

\section{Readability and Image Quality}
\label{app:readability}

Table~\ref{tab:app-degradation} gives the per-model readability
profile underlying \S\ref{sec:readability}: identification F1 on the
low ($\leq 2$) and high ($\geq 4$) bands, the retention ratio between
them, output validity on the low band, and the per-prescription
Spearman correlation of F1 with rated readability. The degradation is
unanimous (high-band F1 exceeds low-band F1 in 20 of 20 models) and
runs through two channels that the table separates. Accuracy falls,
but so does the model's willingness or ability to emit parseable
output at all: low-band validity ranges from 100\% down to 29.3\%,
so for several models a large share of the low-readability penalty
is non-response rather than misreading.
Table~\ref{tab:readability} shows the full four-band profile for one
such model, Claude-Haiku-4.5, in which both channels are visible at
once: F1 falls from 14.2 to 5.2 across bands while validity collapses
from 88.5\% to 51.7\%.

This is why the retention ratio is comparable only among
full-coverage models. For the models marked $^\dagger$, a
depressed low-band F1 partly reflects unanswered prescriptions rather
than reading skill, and their ratios are correspondingly
uninterpretable as robustness measures.

Among the remainder, low- and high-band F1 are strongly associated
(Spearman $\rho$=+0.91, $p<0.001$), and retention tracks overall
capability, as reported in \S\ref{sec:readability}.

The correlation column is reported for completeness rather than as
primary evidence. All 20 models are scored on one shared test set, so
the coefficients are not independent replications; they are small in
absolute terms, and their intervals overlap across nearly every pair
of models. The banded F1 profiles, not these coefficients, carry the
readability argument.

\paragraph{Image quality.}
Annotators rated image capture quality alongside handwriting
readability on the same prescriptions, which
lets us ask whether the benchmark's difficulty is a property of the
handwriting or of the photograph. Table~\ref{tab:app-quality} repeats
the banded analysis over image-quality bands. Both ratings predict
performance, but readability predicts it more strongly on every axis
we can compare. The per-prescription correlation with readability
exceeds the correlation with image quality in 18 of 20 models and is
reversed in none; the two ties (Qwen3.5-2B, Gemma-3-4B) fall among
the weakest models, where both coefficients sit near the resolution
of the estimate. The banded profiles separate the two ratings more
sharply than the correlations do: median retention is 0.47 across
readability bands against 0.69 across quality bands, so models lose
roughly twice as much performance to illegible handwriting as to poor
capture. The output-failure channel behaves the same way: models
whose validity collapses on the least legible prescriptions
(Qwen3-VL-32B, 37.9\%; Claude-Haiku-4.5, 51.7\%) retain more of it on
the lowest-quality images (49.5\% and 60.6\%).

Two cautions. All 20 models are scored on one shared test set, so
these are unanimous directions rather than independent replications.
And the two ratings are themselves correlated
(Spearman $\rho$=0.48), since blurred capture makes
handwriting harder to read; the comparison identifies which rating
carries more of the signal, not two independent causes.

\begin{table}[t]
\centering
\scriptsize
\setlength{\tabcolsep}{1.5pt}
\renewcommand{\arraystretch}{1.04}
\begin{tabular}{@{}lrrrrc@{}}
\toprule
Model & F1 low & F1 high & Ret. & Valid$_{\text{low}}$ & $\rho$ \\
\midrule
Gemini-3.1-Pro$^\dagger$
  & \cellcolor{babyblue!70}33.6 & \cellcolor{babyblue!70}41.0 & \cellcolor{babyblue!70}0.82 & \cellcolor{babyblue!58}87.9
  & $0.05 \pm 0.06$ \\
Claude-Sonnet-5
  & \cellcolor{babyblue!38}19.3 & \cellcolor{babyblue!54}34.0 & \cellcolor{babyblue!41}0.57 & \cellcolor{babyblue!57}87.1
  & $0.13 \pm 0.05$ \\
Grok-4.5
  & \cellcolor{babyblue!43}21.5 & \cellcolor{babyblue!51}32.7 & \cellcolor{babyblue!51}0.66 & \cellcolor{babyblue!68}98.3
  & $0.10 \pm 0.05$ \\
GPT-5.6-Luna
  & \cellcolor{babyblue!34}17.8 & \cellcolor{babyblue!41}28.0 & \cellcolor{babyblue!49}0.64 & \cellcolor{babyblue!44}74.1
  & $0.10 \pm 0.05$ \\
Gemini-2.5-Flash-Lite
  & \cellcolor{babyblue!28}15.1 & \cellcolor{babyblue!37}26.1 & \cellcolor{babyblue!42}0.58 & \cellcolor{babyblue!70}100.0
  & $0.10 \pm 0.05$ \\
MiniMax-M3
  & \cellcolor{babyblue!20}11.5 & \cellcolor{babyblue!30}23.0 & \cellcolor{babyblue!33}0.50 & \cellcolor{babyblue!51}81.0
  & $0.11 \pm 0.05$ \\
Llama-4-Maverick
  & \cellcolor{babyblue!17}10.4 & \cellcolor{babyblue!27}21.9 & \cellcolor{babyblue!29}0.47 & \cellcolor{babyblue!69}99.1
  & $0.12 \pm 0.05$ \\
Qwen3-VL-235B$^\dagger$
  & \cellcolor{babyblue!25}13.7 & \cellcolor{babyblue!27}21.9 & \cellcolor{babyblue!48}0.63 & \cellcolor{babyblue!18}47.4
  & $0.09 \pm 0.05$ \\
Qwen2.5-VL-72B
  & \cellcolor{babyblue!22}12.4 & \cellcolor{babyblue!26}21.5 & \cellcolor{babyblue!42}0.58 & \cellcolor{babyblue!70}100.0
  & $0.09 \pm 0.05$ \\
Gemma-3-27B
  & \cellcolor{babyblue!12}7.9 & \cellcolor{babyblue!21}19.3 & \cellcolor{babyblue!22}0.41 & \cellcolor{babyblue!66}95.7
  & $0.12 \pm 0.05$ \\
Qwen3-VL-32B$^\dagger$
  & \cellcolor{babyblue!14}9.0 & \cellcolor{babyblue!18}17.8 & \cellcolor{babyblue!34}0.51 & \cellcolor{babyblue!9}37.9
  & $0.10 \pm 0.05$ \\
Qwen2.5-VL-7B$^\dagger$
  & \cellcolor{babyblue!10}6.9 & \cellcolor{babyblue!11}14.8 & \cellcolor{babyblue!29}0.47 & \cellcolor{babyblue!38}68.1
  & $0.09 \pm 0.05$ \\
Claude-Haiku-4.5$^\dagger$
  & \cellcolor{babyblue!6}5.2 & \cellcolor{babyblue!9}13.7 & \cellcolor{babyblue!19}0.38 & \cellcolor{babyblue!22}51.7
  & $0.11 \pm 0.05$ \\
Gemma-3-12B
  & \cellcolor{babyblue!5}4.7 & \cellcolor{babyblue!8}13.2 & \cellcolor{babyblue!16}0.36 & \cellcolor{babyblue!70}100.0
  & $0.11 \pm 0.05$ \\
Qwen3-VL-4B$^\dagger$
  & \cellcolor{babyblue!8}6.1 & \cellcolor{babyblue!7}12.9 & \cellcolor{babyblue!29}0.47 & \cellcolor{babyblue!0}29.3
  & $0.09 \pm 0.05$ \\
Mistral-Small
  & \cellcolor{babyblue!0}2.7 & \cellcolor{babyblue!5}12.1 & \cellcolor{babyblue!0}0.22 & \cellcolor{babyblue!70}100.0
  & $0.13 \pm 0.05$ \\
Qwen3.5-2B
  & \cellcolor{babyblue!6}5.4 & \cellcolor{babyblue!4}11.4 & \cellcolor{babyblue!29}0.47 & \cellcolor{babyblue!67}97.4
  & $0.08 \pm 0.05$ \\
Qwen2.5-VL-3B
  & \cellcolor{babyblue!5}4.9 & \cellcolor{babyblue!4}11.3 & \cellcolor{babyblue!24}0.43 & \cellcolor{babyblue!70}100.0
  & $0.09 \pm 0.05$ \\
Qwen3-VL-2B
  & \cellcolor{babyblue!1}3.0 & \cellcolor{babyblue!3}11.0 & \cellcolor{babyblue!6}0.27 & \cellcolor{babyblue!54}83.6
  & $0.11 \pm 0.05$ \\
Gemma-3-4B$^\dagger$
  & \cellcolor{babyblue!3}4.1 & \cellcolor{babyblue!0}9.7 & \cellcolor{babyblue!23}0.42 & \cellcolor{babyblue!35}64.7
  & $0.08 \pm 0.05$ \\
\bottomrule
\end{tabular}
\caption{Per-model readability degradation.
\emph{F1 low/high}: identification F1 (\%) on the low
($\leq 2$) and high ($\geq 4$) readability bands;
\emph{Ret.}: retention ratio (F1 low\,/\,F1 high);
\emph{Valid$_{\text{low}}$}: output validity (\%) on the
low band; $\rho$: per-prescription Spearman correlation
of F1 with rated readability, with 95\% bootstrap CI
half-widths. The interval excludes zero for 19 of 20
models; the exception, Gemini-3.1-Pro, has its
readability signal masked by overall non-response.
Cell shading is min--max normalized per column (darker =
higher); the $\rho$ column is unshaded, as its
differences across models fall within overlapping
intervals. $^\dagger$: overall validity below 90\%
(Table~\ref{tab:main}); low-band values for these models
partly reflect non-response.}
\label{tab:app-degradation}
\end{table}

\begin{table}[t]
\centering\small
\setlength{\tabcolsep}{3.6pt}
\begin{tabular}{lrrrr}
\toprule
Readability & $n$ & Valid & F1 (all) & F1 (ans.) \\
\midrule
Low ($\leq$2)   & 116 & 51.7 &  5.2\,{\scriptsize$\pm$4.3} &  6.3 \\
Medium (3)      & 290 & 80.7 & 10.9\,{\scriptsize$\pm$2.5} & 11.7 \\
High (4)        & 451 & 91.6 & 13.0\,{\scriptsize$\pm$2.1} & 13.5 \\
Highest (5)     & 670 & 88.5 & 14.2\,{\scriptsize$\pm$1.9} & 14.8 \\
\bottomrule
\end{tabular}
\caption{Identification F1 (\%) by readability band for an illustrative model (Claude-Haiku-4.5); all 20 models degrade monotonically (Table~\ref{tab:app-degradation}). $\pm$: 95\% bootstrap CI half-widths. Degradation combines lower accuracy with collapsing output validity.}
\label{tab:readability}
\end{table}

\begin{table}[t]
\centering
\scriptsize
\setlength{\tabcolsep}{1.5pt}
\renewcommand{\arraystretch}{1.04}
\begin{tabular}{@{}lrrrrc@{}}
\toprule
Model & F1 low & F1 high & Ret. & Valid$_{\text{low}}$ & $\rho$ \\
\midrule
Gemini-3.1-Pro$^\dagger$
  & \cellcolor{babyblue!70}30.5 & \cellcolor{babyblue!70}40.2 & \cellcolor{babyblue!44}0.76 & \cellcolor{babyblue!54}85.9
  & $0.02 \pm 0.05$ \\
Claude-Sonnet-5
  & \cellcolor{babyblue!51}23.6 & \cellcolor{babyblue!52}33.5 & \cellcolor{babyblue!34}0.70 & \cellcolor{babyblue!60}90.9
  & $0.08 \pm 0.05$ \\
Grok-4.5
  & \cellcolor{babyblue!49}22.9 & \cellcolor{babyblue!48}32.0 & \cellcolor{babyblue!37}0.72 & \cellcolor{babyblue!68}98.0
  & $0.03 \pm 0.05$ \\
GPT-5.6-Luna
  & \cellcolor{babyblue!27}14.7 & \cellcolor{babyblue!35}27.9 & \cellcolor{babyblue!9}0.53 & \cellcolor{babyblue!42}76.8
  & $0.08 \pm 0.05$ \\
Gemini-2.5-Flash-Lite
  & \cellcolor{babyblue!37}18.2 & \cellcolor{babyblue!28}25.0 & \cellcolor{babyblue!39}0.73 & \cellcolor{babyblue!70}100.0
  & $0.04 \pm 0.05$ \\
MiniMax-M3
  & \cellcolor{babyblue!20}11.8 & \cellcolor{babyblue!20}22.5 & \cellcolor{babyblue!9}0.53 & \cellcolor{babyblue!48}82.8
  & $0.08 \pm 0.05$ \\
Qwen3-VL-235B$^\dagger$
  & \cellcolor{babyblue!29}15.3 & \cellcolor{babyblue!17}21.4 & \cellcolor{babyblue!37}0.72 & \cellcolor{babyblue!13}55.6
  & $0.05 \pm 0.05$ \\
Llama-4-Maverick
  & \cellcolor{babyblue!19}11.5 & \cellcolor{babyblue!17}21.2 & \cellcolor{babyblue!11}0.54 & \cellcolor{babyblue!69}99.0
  & $0.07 \pm 0.05$ \\
Qwen2.5-VL-72B
  & \cellcolor{babyblue!28}14.8 & \cellcolor{babyblue!15}20.7 & \cellcolor{babyblue!35}0.71 & \cellcolor{babyblue!70}100.0
  & $0.04 \pm 0.05$ \\
Gemma-3-27B
  & \cellcolor{babyblue!14}9.8 & \cellcolor{babyblue!11}18.7 & \cellcolor{babyblue!7}0.52 & \cellcolor{babyblue!66}97.0
  & $0.04 \pm 0.05$ \\
Qwen3-VL-32B$^\dagger$
  & \cellcolor{babyblue!21}12.1 & \cellcolor{babyblue!8}17.3 & \cellcolor{babyblue!34}0.70 & \cellcolor{babyblue!6}49.5
  & $0.05 \pm 0.05$ \\
Qwen2.5-VL-7B$^\dagger$
  & \cellcolor{babyblue!18}11.1 & \cellcolor{babyblue!2}14.2 & \cellcolor{babyblue!51}0.78 & \cellcolor{babyblue!42}76.8
  & $0.05 \pm 0.05$ \\
Claude-Haiku-4.5$^\dagger$
  & \cellcolor{babyblue!12}9.0 & \cellcolor{babyblue!0}13.2 & \cellcolor{babyblue!30}0.68 & \cellcolor{babyblue!21}60.6
  & $0.07 \pm 0.05$ \\
Gemma-3-12B
  & \cellcolor{babyblue!12}8.9 & \cellcolor{babyblue!0}12.9 & \cellcolor{babyblue!32}0.69 & \cellcolor{babyblue!70}100.0
  & $0.04 \pm 0.05$ \\
Qwen3-VL-4B$^\dagger$
  & \cellcolor{babyblue!7}7.3 & \cellcolor{babyblue!0}12.1 & \cellcolor{babyblue!18}0.60 & \cellcolor{babyblue!0}35.4
  & $0.03 \pm 0.05$ \\
Mistral-Small
  & \cellcolor{babyblue!3}6.1 & \cellcolor{babyblue!0}11.7 & \cellcolor{babyblue!7}0.52 & \cellcolor{babyblue!70}100.0
  & $0.08 \pm 0.05$ \\
Qwen3.5-2B
  & \cellcolor{babyblue!4}6.3 & \cellcolor{babyblue!0}11.1 & \cellcolor{babyblue!16}0.57 & \cellcolor{babyblue!69}99.0
  & $0.09 \pm 0.05$ \\
Qwen2.5-VL-3B
  & \cellcolor{babyblue!8}7.6 & \cellcolor{babyblue!0}10.9 & \cellcolor{babyblue!34}0.70 & \cellcolor{babyblue!70}100.0
  & $0.04 \pm 0.05$ \\
Qwen3-VL-2B
  & \cellcolor{babyblue!16}10.1 & \cellcolor{babyblue!0}10.8 & \cellcolor{babyblue!70}0.94 & \cellcolor{babyblue!55}86.9
  & $0.05 \pm 0.05$ \\
Gemma-3-4B$^\dagger$
  & \cellcolor{babyblue!0}4.5 & \cellcolor{babyblue!0}9.4 & \cellcolor{babyblue!0}0.47 & \cellcolor{babyblue!29}67.7
  & $0.04 \pm 0.05$ \\
\bottomrule
\end{tabular}
\caption{Per-model image-quality degradation, computed identically to
Table~\ref{tab:app-degradation}. \emph{F1 low/high}: identification
F1 (\%) on the low ($\leq 2$) and high ($\geq 4$) image-quality
bands; \emph{Ret.}: retention ratio; \emph{Valid$_{\text{low}}$}:
output validity (\%) on the low-quality band; $\rho$:
per-prescription Spearman correlation of F1 with rated image quality,
with 95\% bootstrap CI half-widths. Intervals exclude zero for 9 of
20 models, against 19 of 20 for readability: the image-quality
association is weaker and less consistently separable from zero,
though the interval widths admit a small effect in every model.
Qwen3-VL-2B's near-flat retention (0.94) reflects performance close
to the floor in both bands rather than robustness. Cell shading is
min--max normalized per column (darker = higher); the $\rho$ column
is unshaded. $^\dagger$: overall validity below 90\%
(Table~\ref{tab:main}); low-band values for these models partly
reflect non-response.}
\label{tab:app-quality}
\end{table}

\section{Clean-Text Upper Bound and Transcription Cascade}
\label{app:oracle}

\paragraph{Setup.} Thirty prescriptions were sampled with seed
20260920, ten from each readability band ($\leq$2, $=$3, $\geq$4;
82 gold medications). In the clean-text condition, each model
receives the identical extraction prompt and JSON schema as the
main evaluation (Appendix~\ref{app:prompt}), preceded by ``Clean
prescription text:'' and, in place of the image, one numbered line
per medication containing the normalized gold values in schema
field order, pipe-separated, without field labels, with null
fields omitted. Because this text is already recognized and
normalized, the condition is an optimistic upper bound on
extraction from recovered content, not an independent
verbatim-transcription oracle. In the cascade condition,
Qwen3-VL-8B-Instruct (revision \texttt{0c351dd}, greedy decoding,
256 new tokens) transcribes each image verbatim, prompted to apply
no normalization and to emit \texttt{[illegible]} per unreadable
line (repeated \texttt{[illegible]} loops collapsed post hoc); all
three models then extract from this shared transcript. Extraction
used greedy decoding with up to 768 tokens; scoring is unchanged
(\S\ref{subsec:matching_ident}, \S\ref{sec:fieldscoring}).
Confidence intervals are paired bootstrap over prescriptions
(2{,}000 resamples); software: \texttt{transformers} 4.57.6,
\texttt{torch} 2.6.0. Qwen3-VL-8B was added for this pilot and is
not part of the main leaderboard.

\paragraph{Results.} Table~\ref{tab:oracle} reports identification
F1 per model and condition. Clean-text gains over images are
+79.8--82.7\,pp with paired-bootstrap 95\% CIs excluding zero. The
cascade is nominally below end-to-end extraction for all three
models, but the paired differences are not significant (CIs
$[-13.8, +1.5]$, $[-20.3, +0.8]$, $[-19.4, +1.5]$): the cascade is
no better than direct extraction. Its transcripts contain gold
medication names verbatim in at most 8/82 cases by exact match (a
lower bound; by readability band: 2/26 at $\leq$2, 4/24 at $=$3,
2/32 at $\geq$4), and the 256-token limit may have truncated some
transcripts. On the 20 medications with dose value, dose unit,
route, and form all populated in gold, exact-name-plus-core
accuracy rises from 0--5\% (images) to 85--90\% (clean text);
accuracy over all eight fields from clean text reaches only
34--67\%, so free-text fields remain unsolved even with content
supplied.

\paragraph{Interpretation and limits.} The clean-text condition
removes recognition and normalization jointly and presents content
in schema order, so it overstates what a true transcription oracle
may achieve; it bounds the upstream content-recovery bottleneck
rather than decomposing it. The transcriber is a small VLM, not a
dedicated handwriting-OCR system, so the cascade result
characterizes VLM transcription, not the best achievable OCR. The
sample is small (30 prescriptions, three small open models) and
supports the bottleneck claim, not fine-grained comparisons.

\begin{table}[t]
\centering\small
\begin{tabular}{lccc}
\toprule
Model & Image & Clean text & Cascade \\
\midrule
Qwen3-VL-2B & 13.5 & 96.2 & 7.6 \\
Qwen3-VL-4B & 17.8 & 97.6 & 7.5 \\
Qwen3-VL-8B & 17.0 & 96.9 & 7.8 \\
\bottomrule
\end{tabular}
\caption{Identification F1 (\%) on 30 readability-stratified
prescriptions (82 gold medications): original images,
annotation-derived clean text, and the transcribe-then-extract
cascade (Qwen3-VL-8B transcribing), under the identical prompt and
scoring. Cascade--image differences are not significant (paired
95\% CIs include zero).}
\label{tab:oracle}
\end{table}

\section{Within-Family Scaling}
\label{app:scaling}
Table~\ref{tab:app-scaling} gives the per-size profiles for the three families with at least two evaluated members. Families with a single member, undisclosed parameter counts, or mixed generations do not form a valid scaling series and are excluded. Within every family, F1 rises with size, the registry-unresolved insertion share falls, and the error mass shifts from omission toward substitution: the detection-before-transcription transition of \S\ref{sec:decomp}. Gemma-3 is monotonic on every axis; Qwen2.5-VL shows the sharpest omission collapse at 72B (omission halves while substitution rises to 61.7\%). These relationships hold within families only: Mistral-Small has low F1 yet the lowest unresolved-string share of all models, so no cross-family scaling claim is made. Qwen3-VL-4B's row should be read cautiously: its 61.5\% validity is a partial protocol failure that depresses its F1, omission, and field-recall values, and its apparent dips against 2B are attributable to non-response rather than scale.

\begin{table}[t]
\centering\small
\setlength{\tabcolsep}{3pt}
\begin{tabular}{lrrrrrr}
\toprule
Size & Valid & F1 & Om.\ & Sub.\ & Field $\bar{R}$ & Unres.\ \\
\midrule
\multicolumn{7}{l}{\textit{Gemma-3}} \\
4B & \cellcolor{babyblue!52}89.8 & \cellcolor{babyblue!0}8.5 & \cellcolor{babyblue!45}38.4 & \cellcolor{babyblue!39}53.1 & \cellcolor{babyblue!0}3.0 & \cellcolor{babyblue!70}50.7 \\
12B & \cellcolor{babyblue!70}99.9 & \cellcolor{babyblue!18}11.1 & \cellcolor{babyblue!28}31.4 & \cellcolor{babyblue!53}57.0 & \cellcolor{babyblue!10}6.5 & \cellcolor{babyblue!48}43.4 \\
27B & \cellcolor{babyblue!69}99.1 & \cellcolor{babyblue!51}16.1 & \cellcolor{babyblue!11}24.4 & \cellcolor{babyblue!61}59.2 & \cellcolor{babyblue!37}16.0 & \cellcolor{babyblue!28}37.1 \\
\midrule
\multicolumn{7}{l}{\textit{Qwen2.5-VL}} \\
3B & \cellcolor{babyblue!69}99.1 & \cellcolor{babyblue!8}9.7 & \cellcolor{babyblue!67}47.9 & \cellcolor{babyblue!5}43.5 & \cellcolor{babyblue!19}9.7 & \cellcolor{babyblue!56}46.2 \\
7B & \cellcolor{babyblue!37}81.7 & \cellcolor{babyblue!26}12.4 & \cellcolor{babyblue!59}44.5 & \cellcolor{babyblue!10}45.0 & \cellcolor{babyblue!33}14.6 & \cellcolor{babyblue!54}45.5 \\
72B & \cellcolor{babyblue!70}99.9 & \cellcolor{babyblue!67}18.4 & \cellcolor{babyblue!0}19.9 & \cellcolor{babyblue!70}61.7 & \cellcolor{babyblue!68}26.8 & \cellcolor{babyblue!0}27.8 \\
\midrule
\multicolumn{7}{l}{\textit{Qwen3-VL}} \\
2B & \cellcolor{babyblue!61}94.7 & \cellcolor{babyblue!3}9.0 & \cellcolor{babyblue!50}40.7 & \cellcolor{babyblue!33}51.4 & \cellcolor{babyblue!49}20.3 & \cellcolor{babyblue!39}40.6 \\
4B$^\dagger$ & \cellcolor{babyblue!0}61.5 & \cellcolor{babyblue!14}10.6 & \cellcolor{babyblue!70}49.0 & \cellcolor{babyblue!0}42.1 & \cellcolor{babyblue!34}14.8 & \cellcolor{babyblue!24}35.7 \\
32B & \cellcolor{babyblue!29}77.6 & \cellcolor{babyblue!44}15.0 & \cellcolor{babyblue!31}32.9 & \cellcolor{babyblue!41}53.6 & \cellcolor{babyblue!70}27.6 & \cellcolor{babyblue!5}29.5 \\
235B & \cellcolor{babyblue!36}81.0 & \cellcolor{babyblue!70}18.9 & \cellcolor{babyblue!22}29.2 & \cellcolor{babyblue!40}53.4 & \cellcolor{babyblue!56}22.6 & \cellcolor{babyblue!6}29.9 \\
\bottomrule
\end{tabular}
\caption{Within-family scaling. \emph{Om./Sub.}: omission and substitution shares of gold medications (complementary error shares; substitution rises with scale because omission falls, so no direction arrow applies); \emph{Field $\bar{R}$}: mean deployment field recall; \emph{Unres.}: registry-unresolved share of insertions (\%). Higher is better for Valid, F1, and Field $\bar{R}$; lower is better for Om.\ and Unres. Cell shading is min--max normalized per column across all rows (darker = higher). Qwen3-VL-235B is a mixture-of-experts model ($\approx$22B active parameters). $^\dagger$Qwen3-VL-4B: 61.5\% validity, a partial protocol failure; interpret its non-monotonic values cautiously.}
\label{tab:app-scaling}
\end{table}

\section{Human Reference: Failure Decomposition}
\label{app:human-decomp}

Table~\ref{tab:app-human-decomp} applies the failure decomposition of
\S\ref{sec:decomp} to the three independent pharmacists of
\S\ref{sec:human} and to the three strongest models, all on the same
500-prescription subset and through the same pipeline, including the
permissive diagnostic alignment. Because the pipeline is unchanged,
the counts here reproduce the identification F1 of
Table~\ref{tab:human} for every reader.

Three observations. First, professional reading is not error-free:
pooled across 4{,}992 medication judgments, pharmacists misname 4.9\%
of gold medications and miss 1.6\%. This is the empirical content of
the $\sim$94 ceiling: a share of these prescriptions is genuinely
ambiguous, and the benchmark should not be read as though 100 were
attainable.

Second, the \emph{shape} of professional error matches the shape of
strong-model error while its magnitude does not. Pharmacists are
substitution-dominant, with roughly three substitutions per omission
(246 vs.\ 78), a profile close to Claude-Sonnet-5 (3.9) and Grok-4.5
(4.1). What separates them is scale, not kind: the same ordering of
detection before transcription holds at the human ceiling, an order
of magnitude lower. Gemini-3.1-Pro is the exception, and only
apparently so: its omission share is inflated by 25.8\%
non-response on this subset rather than by genuine skipping.

Third, one error class is absent from professional reading entirely.
Across 4{,}992 judgments the three pharmacists produced \emph{zero}
insertions, while the three models emitted 148, 196, and 261
medications with no gold counterpart. Substitutions and omissions are
errors a pharmacist reviewer is trained to anticipate, since they are
the errors pharmacists themselves make; a medication that appears in
the output and nowhere on the page has no counterpart in professional
practice, and a reviewer has no prior that tells them to look for it.
This asymmetry is the commission axis of \S\ref{sec:danger}, and it
is the clearest reason model output cannot be reviewed the way a
colleague's transcription would be.

\begin{table}[h]
\centering\small
\setlength{\tabcolsep}{2.5pt}
\begin{tabular}{lrrrr}
\toprule
Reader & TP & SUB & OM & INS \\
\midrule
Pharmacist 1 & 1{,}562 (93.9) & 78 (4.7) & 24 (1.4) & 0 \\
Pharmacist 2 & 1{,}528 (91.8) & 104 (6.3) & 32 (1.9) & 0 \\
Pharmacist 3 & 1{,}578 (94.8) & 64 (3.9) & 22 (1.3) & 0 \\
\textbf{Pooled} & 4{,}668 (93.5) & 246 (4.9) & 78 (1.6) & \textbf{0} \\
\midrule
Gemini-3.1-Pro & 512 (30.8) & 574 (34.5) & 578 (34.7) & 148 \\
Claude-Sonnet-5 & 521 (31.3) & 911 (54.8) & 232 (13.9) & 196 \\
Grok-4.5 & 472 (28.4) & 957 (57.5) & 235 (14.1) & 261 \\
\bottomrule
\end{tabular}
\caption{Failure decomposition on the shared 500-prescription subset
(1{,}664 gold medications per reader; \% of gold in parentheses),
scored by the identical pipeline including diagnostic alignment.
TP\,+\,SUB\,+\,OM sums to the gold total for every reader; insertions
are additional emitted medications and fall outside that sum.
Gemini-3.1-Pro's omission share is inflated by its 25.8\% invalid
output on this subset, not by genuine skipping.}
\label{tab:app-human-decomp}
\end{table}
\section{Run-to-Run Repeatability}
\label{app:repeat}

We evaluated every API-served model three times (the original
full-corpus run plus two independent reruns) on the same random
100-prescription subset (320 gold medications), with identical
prompts, images, decoding settings (temperature~0, maximum output
2{,}048 tokens), and access routes (Appendix~\ref{app:repro}).
Table~\ref{tab:repeat} reports each model's identification F1
range across the three runs.

Variation is small for most models: ten of the 15 vary by at most
1.2 points, and the ordering of the three models spanning the
leaderboard bands (Claude-Sonnet-5 $>$ Grok-4.5 $>$
Gemini-2.5-Flash-Lite) is preserved in every run. The two widest
ranges belong to Gemini-3.1-Pro (23.8--39.0) and Mistral-Small
(4.4--8.3); for Gemini-3.1-Pro this mirrors its output-validity
instability (Table~\ref{tab:main}), and its range overlaps
Claude-Sonnet-5's, so the full-corpus gap between the two F1
leaders should not be read as run-stable. Overlapping ranges among
mid-table models likewise confirm that adjacent near-tied positions
in Table~\ref{tab:main} are descriptive rather than established
differences. These ranges quantify observed variability under the
evaluated provider routing at the recorded dates; future
provider-side changes may affect exact replication. Self-hosted
models (fixed weights, deterministic decoding) were not re-run.

\begin{table}[t]
\centering\small
\setlength{\tabcolsep}{6pt}
\begin{tabular}{lc}
\toprule
Model & F1 range (3 runs) \\
\midrule
\multicolumn{2}{l}{\textit{Closed-source}} \\
Gemini-3.1-Pro         & 23.8--39.0 \\
Claude-Sonnet-5        & 28.6--29.5 \\
Grok-4.5               & 26.0--27.2 \\
GPT-5.6-Luna           & 16.6--22.1 \\
Gemini-2.5-Flash-Lite  & 20.2--20.8 \\
Claude-Haiku-4.5       & 10.4--11.4 \\
\midrule
\multicolumn{2}{l}{\textit{Open-weight}} \\
MiniMax-M3             & 16.9--19.7 \\
Llama-4-Maverick       & 18.0--18.8 \\
Qwen3-VL-235B-A22B     & 13.7--17.5 \\
Qwen3-VL-32B           & 13.5--14.7 \\
Qwen2.5-VL-72B         & 13.9--14.6 \\
Gemma-3-27B            & 12.1--13.1 \\
Gemma-3-12B            & 9.4--10.0 \\
Mistral-Small          & 4.4--8.3 \\
Gemma-3-4B             & 7.9--9.1 \\
\bottomrule
\end{tabular}
\caption{Identification F1 (\%) ranges over three runs on a fixed
100-prescription subset (320 gold medications), for all 15
API-served models, in Table~\ref{tab:main} order within each group.
Ten of 15 vary by $\leq$1.2 points; the ordering
Sonnet-5~$>$~Grok-4.5~$>$~Flash-Lite holds in every run, and
near-tied leaderboard positions remain descriptive.}
\label{tab:repeat}
\end{table}

\section{Reproducibility Record}
\label{app:repro}

Fifteen models were accessed through the OpenRouter API with default
provider routing; five open-weight models were self-hosted from their
public Hugging Face releases on a single NVIDIA A100 (80\,GB) GPU.
The exact requested identifier and access route for every evaluated
model are given in Table~\ref{tab:app-repro}.

All evaluations were run on 2026-07-10 with temperature 0, a single
run per prescription, one image per request, a maximum output length
of 2{,}048 tokens for all models, and the fixed prompt of
Appendix~\ref{app:prompt}. Images were sent as JPEG at their original
resolution, with no resizing, cropping, or other transformation;
identical images were sent to every model. Transport-level failures
(HTTP errors, timeouts) were retried up to three times; model
responses themselves were never re-requested.

The LLM judge (\S\ref{sec:fieldscoring}) is the frozen snapshot
\texttt{gpt-5-2025-08-07}, run at temperature 0 with a maximum output
of 64 tokens.
\par\medskip\noindent
\begin{minipage}{\columnwidth}
\centering\scriptsize
\setlength{\tabcolsep}{3pt}
\begin{tabular}{ll}
\toprule
Access & Model identifier \\
\midrule
OpenRouter & \texttt{anthropic/claude-haiku-4.5} \\
OpenRouter & \texttt{anthropic/claude-sonnet-5} \\
OpenRouter & \texttt{google/gemini-2.5-flash-lite} \\
OpenRouter & \texttt{google/gemini-3.1-pro-preview} \\
OpenRouter & \texttt{google/gemma-3-4b-it} \\
OpenRouter & \texttt{google/gemma-3-12b-it} \\
OpenRouter & \texttt{google/gemma-3-27b-it} \\
OpenRouter & \texttt{meta-llama/llama-4-maverick} \\
OpenRouter & \texttt{minimax/minimax-m3} \\
OpenRouter & \texttt{mistralai/mistral-small-2603} \\
OpenRouter & \texttt{openai/gpt-5.6-luna} \\
OpenRouter & \texttt{qwen/qwen2.5-vl-72b-instruct} \\
OpenRouter & \texttt{qwen/qwen3-vl-32b-instruct} \\
OpenRouter & \texttt{qwen/qwen3-vl-235b-a22b-instruct} \\
OpenRouter & \texttt{x-ai/grok-4.5} \\
HF weights & \texttt{Qwen/Qwen2.5-VL-3B-Instruct} \\
HF weights & \texttt{Qwen/Qwen2.5-VL-7B-Instruct} \\
HF weights & \texttt{Qwen/Qwen3-VL-2B-Instruct} \\
HF weights & \texttt{Qwen/Qwen3-VL-4B-Instruct} \\
HF weights & \texttt{Qwen/Qwen3.5-2B} \\
\bottomrule
\end{tabular}
\par\vspace{4pt}
\captionof{table}{Access route and exact requested identifier for every evaluated model (10 July 2026, temperature 0). OpenRouter used default provider routing, so closed-model behavior reflects the providers' deployed versions on that date; ``HF weights'' models ran locally from their public Hugging Face releases.}
\label{tab:app-repro}
\end{minipage}

\end{document}